\documentclass[11pt,a4paper,onecolumn]{article}

\usepackage[margin=1in]{geometry}
\usepackage{authblk}
\usepackage{microtype}
\usepackage[T1]{fontenc}

\usepackage{cite}
\usepackage[hidelinks]{hyperref}
\usepackage{%
subfigure,%
hyperref,%
}
\usepackage[mathscr]{eucal}
\usepackage[normalem]{ulem}
\usepackage[utf8]{inputenc} %
\usepackage[english]{babel}
\usepackage[dvipsnames]{xcolor}
\usepackage[inline]{enumitem}
\usepackage{subcaption}
\usepackage{%
amsfonts,%
amsmath,%
amssymb,%
amsthm,%
array,%
bbm,%
blindtext,%
booktabs,%
comment,%
graphicx,%
microtype,%
paralist,%
pgf,%
pgfgantt,%
pgfplots,%
tabularx,%
textcomp,%
tikz,%
times,%
titlesec,%
url,%
xcolor%
}

\usepgflibrary{%
patterns,%
shapes,%
}

\usepgfplotslibrary{%
dateplot,%
groupplots,%
patchplots,%
 }
 
\usetikzlibrary{%
arrows,%
automata,%
decorations.pathreplacing,%
decorations.text,%
patterns,%
positioning,%
scopes,%
shapes.arrows,%
shapes.geometric,%
}
\pgfplotsset{compat=newest}
\pgfplotsset{compat=1.18}

\theoremstyle{plain}
\newtheorem{thm}{Theorem}
\newtheorem{prop}[thm]{Proposition}
\newtheorem{lem}[thm]{Lemma}

\theoremstyle{definition}
\newtheorem{defn}[thm]{Definition}

\theoremstyle{remark}

\theoremstyle{definition}

\newtheorem{exmp}{Example}

\newtheorem{prob}{Problem}

\theoremstyle{remark}
\newtheorem{rem}{Remark}

\newcommand{\iid}{\emph{i.i.d.}\ }

\newcommand{\eq}[1]{\begin{align*}#1\end{align*}}

\newcommand{\meq}[2]{\begin{xalignat*}{#1}#2\end{xalignat*}}
\newcommand{\meqn}[2]{\begin{xalignat}{#1}#2\end{xalignat}}
\newcommand{\EQ}[1]{\begin{equation*}#1\end{equation*}}
\newcommand{\EQN}[1]{\begin{equation}#1\end{equation}}

\newcommand{\set}[1]{\left\{#1\right\}}
\newcommand{\abs}[1]{\left\lvert#1\right\rvert}
\newcommand{\norm}[1]{\left\lVert#1\right\rVert}
 \newcommand{\setIn}[1]{\mathbbm{1}_{\set{#1}}}
 \newcommand{\inner}[1]{\left\langle#1\right\rangle}
 \newcommand{\Ind}[1]{\mathbbm{1}_{#1}}

\newcommand{\E}{\mathbb{E}}
\newcommand{\N}{\mathbb{N}}
\newcommand{\R}{\mathbb{R}}
\newcommand{\Z}{\mathbb{Z}}

\newcommand{\bT}{\mathbf{T}}

\newcommand{\cA}{\mathcal{A}}
\newcommand{\cB}{\mathcal{B}}
\newcommand{\cC}{\mathcal{C}}
\newcommand{\cD}{\mathcal{D}}

\newcommand{\cM}{\mathcal{M}}

\newcommand{\cP}{\mathcal{P}}
\newcommand{\cR}{\mathcal{R}}

\newcommand{\cU}{\mathcal{U}}
\newcommand{\cW}{\mathcal{W}}
\newcommand{\cX}{\mathcal{X}}
\newcommand{\cY}{\mathcal{Y}}
\newcommand{\cZ}{\mathcal{Z}}

\newcommand{\sF}{\mathscr{F}}
\newcommand{\sG}{\mathscr{G}}

\newcommand{\FCFS}{\mathrm{FCFS}}

\renewcommand{\le}{\leqslant}
\renewcommand{\ge}{\geqslant}

\title{\bfseries Throughput optimal batching of tokens for LLM Inference}

\author[1]{Moonmoon Mohanty\thanks{Corresponding author:
\texttt{moonmoonm@iisc.ac.in}}}
\author[2]{Arpan Mukhopadhyay}
\author[3]{UmaMaheswari Devi}
\author[3]{Pratibha Moogi}
\author[1]{Preetam Patil}
\author[1]{Parimal Parag}

\affil[1]{Department of Electrical and Communication Engineering,\\
Indian Institute of Science, Bengaluru, India}

\affil[2]{University of Warwick, United Kingdom}

\affil[3]{IBM Research, Bengaluru, India}

\date{}

\begin{document}

\maketitle

\begin{abstract}
Efficient large language model (LLM) inference is crucial to meeting the growing demand for generative AI applications. 
LLM inference typically consists of two types of computations: prefill, which is compute-intensive, and decode, which is memory-intensive. 
The schedulers typically batch decodes from several prompts to improve GPU utilization. Earlier, they interleaved prefill and decode phases, which introduced decode stalls and switching-delay overheads. 
Recent works have proposed simultaneous prefill and decode, which eliminate decode stalls and switching overheads, thereby improving system throughput. However, determining the appropriate batch composition remains challenging since a GPU batch's execution time depends on the prefill-decode split. Existing LLM inference engines heuristically compute the prefill-decode split subject to resource constraints. In this article, we propose a measurement-driven analytical framework that predicts the optimal prefill-decode split, thereby maximizing system throughput while minimizing resource waste. We formulate a linear program whose solution guides the construction of our batch-composition-aware scheduling policy. In experiments, we observe up to a 50\% gain in throughput over the baseline scheduling policy.
\end{abstract}

\noindent\textbf{Keywords:}
Optimization, scheduling algorithm, LLM inference

\vspace{0.5em}
%
%


\section{Introduction}

Transformer-based Large language models (LLMs) have demonstrated remarkable capabilities across diverse tasks, such as question answering, code generation, summarization, and logical inference. However, the efficiency of their inference pipeline remains a critical bottleneck, particularly in latency-sensitive and large-scale deployment settings.
A typical inference process in LLMs can be decomposed into two distinct stages: prefill and decode \cite{llm-survey}.
The prefill stage involves processing the input context, while the decode stage iteratively generates tokens conditioned on prior tokens.
During prefill, the incoming prompt is tokenized. 
Tokenized prompts undergo sequential block computations, where each block computation consists of attention through the generation of key-value pairs followed by multi-layer perceptron. 
Key-value (KV) pairs of input tokens are cached in the GPU memory for efficiency.
Prefill phase is highly parallelizable, resulting in high GPU utilization even with a single prompt.
On the other hand, during the decode phase, tokens are generated sequentially, one per iteration.
Each generated token is appended to 
the previously generated tokens, to subsequently generate the next token until an end-of-sequence notification. 


Since the decode phase processes a single token per prompt, the GPU utilization can be very low.
However, multiple input prompts can be batched and decoded concurrently.
Across inference servers such as TGIS \cite{TGIS}, vLLM \cite{vLLM_2023}, and ORCA \cite{ORCA}, {\em dynamic continuous batching\/} or {\em iteration-level batching} is commonly used to improve responsiveness and GPU utilization.
In this batching technique, 
new requests are continually admitted at decode iteration boundaries, 
without waiting for all requests in the ongoing decode batch to complete.
To facilitate accommodating higher number of requests, techniques such as PagedAttention \cite{vLLM_2023} incrementally allocate KV blocks for memory space efficiency and flexibility. 
Subsequent works such as vAttention \cite{vattention2025} explore alternative virtual-memory-based approaches.

One drawback of such a continuous batching approach, though, is that decoding must be stalled to prefill requests admitted midway, which can adversely affect {\em inter-token latency} and the end-to-end response time of ongoing requests.
Such {\em generational stalls\/}, which delay token generation, can occur whenever a request leaves a batch, leading to frequent latency spikes, especially with longer prompts.

Many service techniques have been proposed and implemented to reshape the interaction between these phases to improve utilization, latency, and throughput.
Examples include chunked-prefill with decode-maximal batching (SARATHI) \cite{sarathiserve_2024}; disaggregation of prefill and decode onto separate resources (Splitwise)~\cite{splitwise2024} and DistServe \cite{distserve_2024}; QoS-aware dynamic chunking and scheduling (QoServe) \cite{qoserve2026}; and a vertical re-partitioning of scheduling from tokens to transformer layer groups (layered prefill) \cite{layered_prefill}. Each of these systems demonstrates concrete and distinct operational capabilities: SARATHI uses chunked prefills and decode-maximal batching to enable prefills to ``piggyback'' on decode, demonstrating significant improvements in decode throughput across a variety of models and eliminating generational stalls.
QoServe enables scheduling heterogeneous workloads with varying latency requirements on shared infrastructure. It achieves the goal through dynamic chunking and hybrid prioritization.

DistServe and Splitwise propose an orthogonal approach to improving {\em time-to-first-token\/} (TTFT) and {\em time-per-output-token} (TPOT) metrics by disaggregating prefill and decode computations across different accelerators.
More recently, the layered-prefill paradigm reframes stall-free scheduling along the layer dimension rather than the token dimension, specifically for use with MoE models \cite{MOE2026}.
Within the broad categories of inference pipelining and computation strategies described above, further differences are possible along the dimensions of memory management, request scheduling, kernel optimization (specifically, attention kernels), and model parallelization \cite {llm-survey-2025}.

The systems described above have significantly improved resource utilization and performance in LLM inference deployments, but the theoretical modeling and analyses needed to operate close to optimality are not yet mature. 
Some recent work is directed towards closing this gap.
\cite{bari2025} derives a detailed GPU-aware execution model using microarchitectural characteristics, including GeMM/GeMV behavior and tiling efficiency, to design a throughput-optimal scheduler. 
\cite{dai2026} establishes throughput-optimality results for a broad class of work-conserving inference schedulers. Other recent work studies stability under memory and admission-control constraints. Ao et al. \cite{ao2026} formulate inference as a multi-stage online scheduling problem with endogenous memory growth, linear iteration times, and KV-cache constraints. 
They develop a fluid approximation characterizing both the fluid stability region and the memory requirement.
The authors of \cite{nie2026} develop a queueing theory based framework, incorporating computation and memory constraints, to explicitly derive stability conditions.
Lin et al. \cite{lin2026} develop a model that captures the contention between prefill and decode. 
They formulate scheduling as a stochastic control problem, derive fluid approximations, and establish asymptotic optimality for large heterogeneous GPU clusters.


In this work, our focus is on determining a throughput-optimal scheduling policy for chunked prefilling on servers with colocated prefill and decode. 
We do this by first characterizing the maximum arrival rate that can be supported while maintaining system stability. 
We model the inference serving system and use it to devise a scheduling policy and show that it achieves the specified maximum arrival rate, thereby establishing its optimality. 

The key difference between our work and the closest related work lies in the batch execution-time model. \cite{bari2025} requires detailed knowledge of the GPU microarchitecture, whereas \cite{dai2026} models the execution time as a function of the total token count, independent of the split between profile and decode. Unlike \cite{dai2026}, our policy does not impose a restriction on fully utilizing the available capacity or be work-conserving.

Thus, our results and those of Dai et al. are for different regimes. Under their prefill-decode-split agnostic model, filling up to the capacity is throughput optimal, whereas under our split-aware model, in which a hybrid batch is more expensive than a pure-prefill or pure-decode batch, optimality is contingent on how the batch is split between prefill and decode, and the assignment need not be work-conserving. 
\subsection{Contributions}
This article frames the resource allocation problem as a linear program.
The main contributions are as follows. 
\begin{compactenum}[(a)]
\item 
We develop a system model for LLM inference serving on a single GPU, with support for chunked prefill, as described in Section~\ref {sec:sys}. The time to process each batch depends on its composition.

\item Using our model, we formulate a linear program (LP) whose optimal value provides an upper bound on the maximum supportable prompt arrival rate.
Using the optimal LP solution, we construct a stationary randomized scheduling policy which selects batch compositions according to a probability distribution derived from the optimal action frequencies. 
\item We analytically establish 
that the proposed policy stabilizes the system for all arrival rates within the characterized stability region.

\item We obtain the required parameters for our analytical model through systematic benchmarking.

\item Finally, we implement our proposed scheduling policy and run experiments on the vLLM inference server using an NVIDIA A100 GPU.
We observe a gain of up to 50\% over the baseline scheduler across the workloads and models we evaluated.
\end{compactenum}
\section{System model}
\label{sec:sys}
\begin{figure}[hhh]
\centering
\scalebox{0.4}{\begin{tikzpicture}[
>=latex', node distance=10mm and 4mm,
box/.style ={rectangle, rounded corners=4pt, draw, very thick, minimum height=15mm, minimum width=28mm, align=center},
tok/.style ={box, fill=orange!12, draw=orange!60!black},
detok/.style ={box, fill=orange!12, draw=orange!60!black},
core/.style ={box, draw=teal!60!black, minimum width=80mm, minimum height=70mm},
exec/.style ={box, draw=teal!30!black, minimum width=70mm, minimum height=15mm},
schedbox/.style ={rectangle, rounded corners=6pt, draw=blue!80!black, very thick, fill=blue!5,
                   minimum width=70mm, minimum height=42mm, align=center},
CM/.style ={box, fill=cyan!20, draw=cyan!60!black},
WQ/.style ={box, fill=green!20, draw=green!60!black},
RQ/.style ={box, fill=green!20, draw=green!60!black},
]

\node (in) [align=right] {Input\\prompt};
\node (tok)[tok, right=10mm of in] {Tokenization};
\node (vllm)[core, right=10mm of tok, label=above:VLLM engine core] {};
\node (detk) [detok, right=10mm of vllm] {De-tokenization};
\node (out)[align=left, right=10mm of detk] {Output\\prompt};
\node (exec)[exec, right=15mm of tok, yshift=23mm] {Model executor};
\node (schedbox)[schedbox,right=15mm of tok,  below=5mm of exec, xshift=0.5mm, label=above: Scheduler] {};
\node (wQ)[WQ, anchor=north west, xshift=5mm, yshift=-5mm] at (schedbox.north west) {Waiting Queue};
\node (rQ)[RQ, below=4mm of wQ] {Running Queue};
\node (CM)[CM, right=4mm of wQ,  yshift=-8mm] {KV Cache Manager};

\draw[->, very thick] (in.east)--(tok.west);
\draw[->, very thick] (tok.east)--(vllm.west);
\draw[->, very thick] (vllm.east)--(detk.west);
\draw[->, very thick] (detk.east)--(out.west);

\end{tikzpicture}}
\caption{LLM inference engine}
\label{fig:engine}
\end{figure}
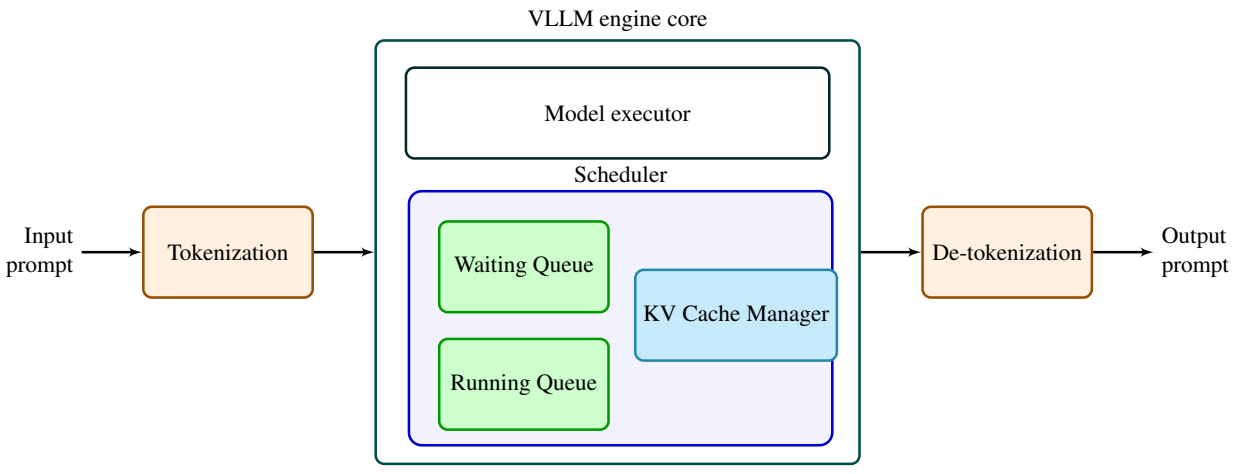

In this section, we describe the inference system that we model in this article.  
Figure \ref{fig:engine} depicts the block diagram of a vLLM inference engine core. 
An incoming request or input prompt is tokenized, appended to the waiting queue, and processed on a first-come, first-served basis when sufficient resources are available. 
The running queue holds the prompts that have completed prefill and are either waiting for or undergoing decode. 
The KV cache manager allocates GPU memory to store key-value pairs, organized into cache pages (PagedAttention).
The model executor launches kernels on the GPU for various computations, such as multi-layer perceptron and attention. 

For inference engines that support mixing prefill and decode tokens in a batch (e.g., vLLM V1), the scheduler constructs a \emph{hybrid batch} comprising prefill and decode tokens. 
The maximum number of tokens per batch is limited by the \emph{token budget}.
We track the following parameters of the inference system: the computation time of a hybrid batch comprising a specified number of prefill and decode tokens; the workload characteristics, such as mean input and output token lengths; and the waiting and running queue lengths.

We define a GPU iteration as the time required to process a batch comprising prefill and decode.
The default scheduler in the vLLM inference engine prioritizes decode tokens and allocates the remaining capacity to prefill.
In contrast, our proposed scheduler explicitly selects the prefill and decode token allocation for each GPU iteration by observing the workload characteristics and the execution time associated
with the selected batch composition.

\noindent\textbf{Notation:} 
We denote the set of first $N$ positive integers as $[N]$, the set of non negative integers as $\Z_+$, the set of positive integers as $\N$, the set of reals as $\R$, the minimum of two numbers $a,b \in \R$ as $a \wedge b$. 
For two vectors $x,y \in \R^d$, if $x_i \le y_i$ for each coordinate $i \in [d]$, then we write $x \le y$. 

\section{Mathematical model}
\label{sec:model}
In this section, we mathematically model the system described in the previous section. 
We assume a time-slotted system, where one time slot corresponds to a single batch compute time, which we refer to as \emph{one GPU iteration time}. 

\subsection{Prompts}
We consider a Poisson arrival of prompts to the inference server with homogeneous rate $\lambda$. 
Let $\xi_k \in \Z_+$ be the number of prompts that arrive in each GPU iteration $k \in \N$ of duration $T_k$, and hence $\E[\xi_k\mid T_k] = \lambda T_k$. 
Since each GPU iteration may be of variable length, the mean number of arrivals in each GPU iteration depends on its duration. 

Further, each prompt arrives with a different number of input tokens. 
The number of output tokens required per prompt is also variable and \emph{a priori} unknown. 
We denote the number of input and output tokens for each prompt $n$ by $I_n$ and $J_n$, respectively. 
We model the sequences $I \triangleq (I_n: n \in \N)$ and $J \triangleq (J_n: n \in \N)$ to be independent and \iid random sequences with means $1/\alpha_I$ and $1/\alpha_J$, respectively.  

\subsection{Prefill and decode} 
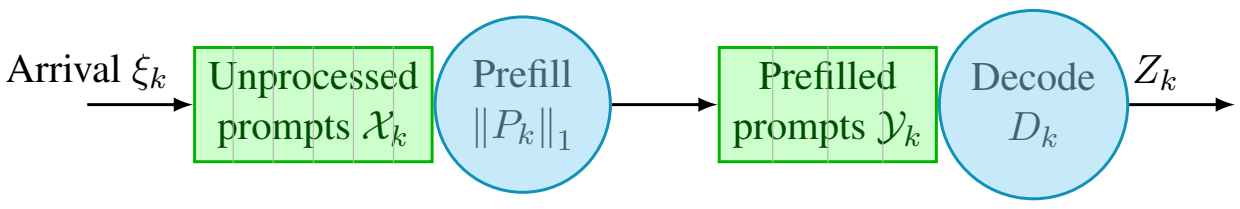
\begin{figure}[hhh]
\centering
\scalebox{0.7}{\begin{tikzpicture}[node distance=1cm, >=latex, thick]
\tikzset{
  queue/.style={draw, rectangle, minimum height=1.0cm, minimum width=2cm, align=center},
  queueColor/.style={fill=#1!20, draw=#1!70!black, text=#1!30!black},
  queueColor/.default=teal,
  server/.style={draw, circle, minimum size=1.5cm, align=center},
  serverColor/.style={fill=#1!20, draw=#1!70!black, text=#1!30!black},
  serverColor/.default=blue,
  divider/.style={gray!60, line width=0.3pt}
}

\newcommand{\queueslots}[2]{%
  \foreach \i in {1,...,\numexpr#2-1\relax}{%
    \draw[divider]
      ($(#1.south west)!{\i/#2}!(#1.south east)$) --
      ($(#1.north west)!{\i/#2}!(#1.north east)$);%
  }%
}

\node (queue1) [queue, queueColor=green] at (0,0) {Unprocessed\\prompts $\cX_k$};
\queueslots{queue1}{6} 
\node (server1) [server, serverColor=cyan, right=of queue1, xshift=-1cm]{Prefill\\$\norm{P_k}_1$};
\node (queue2) [queue, queueColor=green, right=of server1] {Prefilled\\prompts $\cY_k$};
\queueslots{queue2}{4}
\node (server2) [server, serverColor=cyan, right=of queue2, xshift=-1cm]{Decode\\$D_k$};

\draw[<-, thick] (queue1.west) -- ++(-1,0) node[above] {Arrival $\xi_k$};
\draw[->, thick] (server1.east) -- (queue2.west);
\draw[->, thick] (server2.east) -- ++(1,0) node[above, near start] {$Z_k$};
\end{tikzpicture}}
\caption{System model}
\label{fig:tandem}
\end{figure}

Each arriving prompt waits in a queue for its input tokens to be processed, a process referred to as \emph{prefill}.
We refer to the queue of unprocessed prompts as the \emph{waiting queue}.
Once the input tokens are processed, they are placed in the KV cache, and these prompts are said to be \emph{prefilled}.
All the prefilled prompts are queued in the \emph{running queue}.
The prompts that complete prefill are removed from the waiting queue and moved to the running queue, where they wait until decode completion.
Please see Figure \ref{fig:tandem} that illustrates the waiting and running queue.

Each prefilled prompt is processed sequentially to generate an \emph{output} token, which is subsequently appended to the previous tokens corresponding to this prompt in the KV cache.
This processing is called \emph{decode}, and a batch of tokens corresponding to multiple prefilled prompts is decoded in parallel to utilize the available compute. 
A prefilled prompt leaves the running queue after generating the required number of output tokens.
We refer to this event as \emph{decode completion}. 

We sample the time at the end of each GPU iteration $k$. 
At this time, we denote the set of prompts in the system by $\cU_k$. 
Further, the number of remaining unprocessed input tokens and the number of remaining output tokens for each prompt $n \in \cU_k$ at iteration $k$ are denoted by $W_{k,n}$ and $R_{k,n}$, respectively. 
We denote the state of the system at the end of each GPU iteration $k$ by the tuple $(W_k, R_k)$, where $W_k \triangleq (W_{k,n}: n \in \cU_k)$ and $R_k \triangleq (R_{k,n}: n \in \cU_k)$. 
The prompts in the waiting queue are waiting for prefill completion and have unprocessed input tokens, and this set of prompts is denoted by $\cX_k \triangleq \set{n \in \cU_k: W_{k,n} > 0}$. 
Since decode can not start for prompts without prefill completion, the remaining output tokens are $R_{k,n} = J_n$ for each prompt $n \in \cX_k$ in the waiting queue. 
The prompts in the running queue are waiting for decode and have prefilled tokens, and this set of prompts is denoted by $\cY_k \triangleq \set{n \in \cU_k: W_{k,n}= 0}$. 
We note that $\cX_k$ and $\cY_k$ partition the set of all prompts $\cU_k$ in the system, and we denote the number of prompts in the running and the waiting queue by $X_k \triangleq \abs{\cX_k}$ and $Y_k \triangleq \abs{\cY_k}$, respectively. 
We note that the number of input tokens $I_n$ is observable when a prompt $n$ arrives; however, the number of output tokens $J_n$ needed for this prompt is known only at the time of its decode completion. 
Thus, we note that the sequence $R_k$ is not observable \emph{a priori} since the number of output tokens is not known until decode completion. 
However, we do know the number of output tokens that have been generated so far and whether the decode is completed or not, for any prompt $n \in \cU_k$, 

\subsection{Memory constraints} 

TThe GPU stores the key-value pairs extracted during processing of the prompt's input tokens and, for each subsequent output token generated during decode, stores them in the KV cache.
We assume that each prompt is allocated memory equal to the maximum context length, which constrains the total number of prefilled prompts that can be stored in the KV cache at each GPU iteration $k$, denoted by $M$. 
In the real system, $M$ corresponds to the maximum number of concurrent prefilled prompts it can support.
Since $Y_k$ is the number of prefilled prompts in iteration $k$, we have $Y_k \le M$ at all iterations $k$. 

\subsection{Computation constraints} 

There are finitely many cores in each GPU, and each core can allow only a certain amount of hyper-threading. 
This constraint limits the maximum number of tokens that can be computed in parallel in one GPU iteration, and hence the total number of output and prefill tokens that can be generated in each GPU iteration $k$. 
We denote this computation limit by $C$, which corresponds to the token budget in a real LLM inference serving system. 
We assume $C \le M$, and apply this constraint in our work. 

\subsection{Decision variables and iteration time} 
At the beginning of each GPU iteration, one needs to decide how to utilize the available compute budget of $C$. 
In particular, the scheduler needs to decide at each iteration $k$, the number of input tokens $P_{k,n} \le W_{k-1,n}$ to prefill from each unprocessed prompt $n \in \cX_{k-1}$ in the waiting queue, and the decode batch $\cD_k \subseteq \cY_{k-1}$ at the running queue from which one output token is generated for each prompt.  
Defining the number of scheduled prefill tokens $\norm{P_k}_1 \triangleq \sum_{n \in \cX_{k-1}}P_{k,n}$ and the number of scheduled decode tokens $D_k \triangleq \abs{\cD_k}$, where the total number of tokens scheduled to be computed is $\norm{P_k}_1+D_k \le C$ in each iteration $k$. 
In addition, we observe that we cannot do any more prefill if the running queue is full, i.e., $\norm{P_k}_1 = 0$ if $Y_{k-1} = M$. 
A prompt $n \in \cX_{k-1}$ is said to complete prefill in an iteration $k$, when all its residual input tokens $W_{k-1,n}$ have been scheduled and processed, i.e. $P_{k,n} = W_{k-1,n}$. 
Similarly, a prompt $n \in \cY_{k-1}$ is said to complete decode in an iteration $k$, when it has a unit residual output token $R_{k-1,n}=1$ and it is included in the decode batch $\cD_k$. 
In each GPU iteration $k$, one can send a batch of $\norm{P_k}_1$ prefill and $D_k$ decode tokens for compute. 
The duration of the $ k$-th GPU iteration is modeled as
\EQN{
T_k  = T(\norm{P_k}_1,D_k). 
}
The specific form of $T(\norm{P_k}_1, D_k)$ which we obtain from profiling will be discussed in Section \ref{sec:Charac}. 
\begin{defn}
\label{defn:FeasibleAction}
We denote the set of \emph{feasible actions} for each state $(w, r)$ as $\cB(w,r)$ which is a collection of tuple $(u,v)$, where $u$ is a sequence of non-negative numbers and $v$ is a subset of $\set{n: w_n = 0}$, such that 
\meq{3}{
&u \le w,  &&v \subseteq \set{n: w_n = 0}, &&\norm{u}_1+\abs{v} \le C. 
} 
There is an additional constraint on $(u,v)$ that $\norm{u}_1 = 0$ if sequence $w$ has $M$ zero terms.
\end{defn}
\begin{defn}
\label{defn:StPolicy}
A \emph{stationary scheduling policy} $\pi$ is a map $(w, r) \mapsto \cB(w, r)$ that maps the system state $(w,r)$ to a feasible action.  
\end{defn}
\subsection{Process history}
In a fixed iteration $k$, we define the number of prefill completions and the number of decode completions as $\zeta_k$ and $Z_k$ respectively. 
From the definition of random variables $\xi_k, \zeta_k, Z_k$, we can write the number of arrivals to the waiting queue, the number of arrivals to the running queue, and the number of decode completions, all cumulative until end of iteration $k$, as 
\meq{3}{
&N^\xi_k =\sum_{i=1}^k\xi_i, &&N^\zeta_k = \sum_{i=1}^k\zeta_i,&&N^Z_k = \sum_{i=1}^kZ_i.
} 
The number of input and output tokens arriving to the system until the end of iteration $k$, are respectively denoted as 
\meqn{2}{
\label{eqn:InOutTokenCts}
&N^I_k \triangleq \sum_{n=1}^{N^\xi_k}I_n,&&N^J_k \triangleq \sum_{n=1}^{N^\xi_k}J_n.
}
\begin{defn}
\label{defn:Hist}
We define the history of the process until iteration $k$, in terms of the arrival sequence $\xi$, input and output token lengths for each arriving prompt, and the stationary scheduling policy $\pi$, as 
\EQN{
\label{eqn:Hist}
\sF^\pi_k \triangleq \sigma(W_0, R_0, (\xi_i : i \in [k]),(I_n, J_n: n \in [N^\xi_k])).
}
We define a filtration $\sF^\pi_\bullet \triangleq (\sF^\pi_k: k \in \Z_+)$. 
\end{defn}

\subsection{Problem formulation} 
We consider 
the evolution of the system under a stationary scheduling policy $\pi$. 
Recall that the total number of prompts in the system at the end of time slot $k$ is the sum of the number of prompts in the waiting and the running queues, and is given by $X_k+Y_k$.  
The long-term time average of the number of prompts in the system is defined as  
\EQN{
\label{eqn:AvgPrompts}
\rho(\lambda, \pi) \triangleq \limsup_{K\to\infty}\frac{\sum_{k=1}^K(X_{k-1}+Y_{k-1})T_k}{\sum_{k=1}^K T_k}.
}
We define the stability region to be the maximum supportable arrival rate region such that the 
long-term time average of the number of prompts in the system is finite, i.e. 
\EQ{
\lambda^\ast(\pi) \triangleq \sup\set{\lambda > 0: \rho(\lambda, \pi) < \infty}. 
}
\begin{prob}
\label{prob:p1}
We are interested in finding the optimal stationary scheduling policy that maximizes the stability region of the inference system. 
Let $\Pi$ be the collection of all stationary scheduling policies; then we wish to find at least one policy 
\EQ{
\pi^\ast \in \arg\sup\set{\lambda^\ast(\pi): \pi \in \Pi}. 
}
\end{prob}


\section{Analysis} 
\label{sec:Analysis}
We can write the set of prompts in the waiting and running queues at the end of iteration $k$, as  
\meqn{2}{
\label{eqn:PromptsWRQ}
&\cX_k = [N^\xi_k]\setminus [N^\zeta_k],&&\cY_k = [N^\zeta_k]\setminus [N^Z_k].
}
\subsection{Waiting queue evolution}
We write the evolution of remaining unprocessed input tokens at the waiting queue in terms of prefill allocation $P_k \triangleq (P_{k,n}: n \in \cX_{k-1})$ and the number of arrivals $\xi_k$, as 
\EQN{
\label{eqn:WQEvol}
W_{k,n} \triangleq  
\begin{cases}
I_n, & n \in [N^\xi_k]\setminus[N^\xi_{k-1}],\\
W_{k-1,n} - P_{k,n},&n \in \cX_{k-1}.
\end{cases}
}
The number of prompts completing prefill in iteration $k$ is 
\EQN{
\label{eqn:PrefillCompletions}
\zeta_k \triangleq \sum_{n \in \cX_{k-1}}\setIn{W_{k-1,n} = P_{k,n}}.
} 

\subsection{Running queue evolution}
We write the evolution of remaining output tokens for all prompts in the system in terms of decode batch $\cD_k$ and the number of prefill completions $\zeta_k$, as 
\EQN{
\label{eqn:RQEvol}
R_{k,n} \triangleq \begin{cases}
J_n,& n \in [N^\xi_k]\setminus[N^\xi_{k-1}],\\
R_{k-1,n}, & n \in \cX_{k-1},\\
R_{k-1,n} - \setIn{n \in \cD_k}, & n \in \cY_{k-1}.
\end{cases}
}
The number of prompts completing decodes in iteration $k$ is 
\EQN{
\label{eqn:DecodeCompletions}
Z_k \triangleq \sum_{n \in \cD_k}\setIn{R_{k-1,n} = 1}.
} 

\subsection{Markov state evolution}
\begin{lem} 
\label{lem:Meas}
Consider filtration $\sF^\pi_\bullet$ under a stationary scheduling policy $\pi$. 
The random sequences $(\zeta_k: k \in \N)$ and $(Z_k:  k\in \N)$ are adapted to $\sF^\pi_\bullet$ and $(T_k: k \in \N)$ is predictable for $\sF^\pi_\bullet$. 
Further, the evolution of states $(W_k,R_k)$ is Markov. 
\end{lem}
\begin{proof}
Please see Appendix \ref{app:ProofMarkov}.
\end{proof}

\subsection{Scheduling decomposition}
Let $(w,r)$ denote an instance of the system state $(W_k,R_k)$, where $w =(w_n:n \in \cU)$ and $r =(r_n:n \in \cU)$
\begin{defn}
\label{defn:CoarseAction} 
For each state $(w,r)$, we define the set of \emph{coarse actions} $\cC(w,r)$, as 
\eq{
\Big\lbrace z \in \R_+^2: &z_1 \le \norm{w}_1, z_2 \le \sum_{n}\setIn{w_n=0,r_n > 0}, z_1+z_2 \le C,\\
&\neg(\sum_n \setIn{w_n = 0} = M) \vee(z_1 = 0) \Big\rbrace. 
}
We call a map $(w,r) \mapsto \cC(w,r)$ to be \emph{coarse scheduling}.  
\end{defn}
\begin{defn}
For each state $(w,r)$, 
a map $\cC(w,r) \mapsto \cB(w,r)$ is called \emph{token assignment policy}. 
A token assignment policy $\tau$ is said to be \emph{work conserving} if  
\meq{2}{
&\norm{\tau_1(z)}_1 = z_1,&&\abs{\tau_2(z))} = z_2.
}  
\end{defn}
\begin{exmp}[FCFS token assignment] 
\label{exmp:FCFSTA}
Consider a coarse action $(\norm{P_k}_1, D_k)$ and a state $(W_{k-1},R_{k-1})$ at $k$th GPU iteration. 
An FCFS token assignment selects the first $D_k \wedge Y_{k-1}$ prompts in the running queue for the decode batch. 
If $\norm{P_k}_1> 0$, then FCFS token assignment $\tau^\FCFS$ selects the first $\ell$ prompts $\cP_{k,\ell}\subseteq \cX_{k-1}$ in the waiting queue such that 
\EQ{
\sum_{n \in \cP_{k,\ell}}W_{k-1,n} \le \norm{P_k}_1 < \sum_{n \in \cP_{k,\ell+1}}W_{k-1,n}.
}
That is from the waiting queue, all remaining tokens of the first $\ell$ prompts and $\norm{P_k}_1 -\sum_{n \in \cP_{k,\ell}}W_{k-1,n}$ tokens of the $(\ell+1)$th prompt are assigned for prefill.  
In particular, we observe that FCFS token assignment is work conserving. 
\end{exmp}
\begin{rem}
We note that a stationary scheduling policy $\pi$ can be decomposed as $\pi = \tau\circ \sigma$ into coarse scheduling policy $\sigma$ and token assignment policy $\tau$. 
\end{rem}
\subsection{Upper bound on stability region}
\begin{defn}
\label{defn:NominalAction} 
We define the set of \emph{nominal actions} as $\cA \triangleq \set{a \in \R_+^2: a_1 + a_2 \le C}$. 
\end{defn}
Consider a stationary scheduling $\pi = \tau\circ\sigma$, where $\sigma$ is coarse scheduling and $\tau$ is a work conserving token assignment, under which the Markov chain $(W_k,R_k)$ is positive recurrent with an invariant distribution $\mu$. 
Then, this policy induces an invariant distribution  $\nu$ on the set of nominal actions $\cA$, defined as 
$
\nu \triangleq \mu\circ\sigma^{-1}.   
$
Under this policy $\pi$, the mean length of GPU iterations is denoted as 
\EQ{
\bar T^\pi \triangleq \sum_{a \in \cA}T(a)\nu_a.
}

From the ergodicity of Markov chain, Theorem~1.10.2, \cite{norris1997},  
and arrival process being Poisson, it follows from the renewal-reward theorem, \cite{cinlar1975} that at stationarity, the mean number of prompts, input, and output tokens arriving to the system in one time slot are $\lambda\bar T^\pi, {\lambda \bar T^\pi}/{\alpha_I}$, and ${\lambda \bar T^\pi}/{\alpha_J}$ respectively. 
The mean number of prefill and decode tokens in each GPU iteration are denoted as 
\meq{2}{
&\overline{p}^\pi \triangleq \sum_{a \in \cA}a_1\nu_a,&&\overline{d}^\pi \triangleq \sum_{a \in \cA}a_2\nu_a.
}
For the stability of the waiting queue, the mean number of input tokens should be smaller than the number of prefill tokens.  
Similarly, the running queue is stable if the mean number of output tokens is smaller than the number of decoded tokens. 
That is, 
\meqn{2}{
\label{eqn:Stability}
&\frac{\lambda}{\alpha_I} \bar T^\pi \le\overline{p}^\pi,&&\frac{\lambda}{\alpha_J} \bar T^\pi \le \overline{d}^\pi. 
}
We note that the stability region depends solely on the coarse scheduling. 
\begin{defn}
\label{defn:LP}
We define a set of sequences 
\EQ{
G \triangleq \set{\beta \in \R_+^\cA: \sum_{a\in \cA} T(a) \beta_a \le 1},
} 
and a set $F \triangleq \cup_{\beta \in G}F_\beta$, where $F_\beta$ is defined for each sequence $\beta \in \R_+^\cA$, as 
\EQ{
F_\beta \triangleq \set{z \in \R_+^2: z\le \sum_{a\in \cA}a \beta_a}.
} 
For any arrival rate $\lambda \in \R_+$, we define a vector $d_\lambda \triangleq (\frac{\lambda}{\alpha_I},\frac{\lambda}{\alpha_J})\in \R_+^2$, and a linear program
\begin{equation}
\label{eqn:opt}
\max\set{\lambda \in \R_+:d_\lambda \in F}.
\end{equation}
Let $\lambda^\ast$ denote the optimal objective function value of the following linear program, and $\beta^\ast \in G$ s.t. $d_{\lambda^\ast} \in F_{\beta^\ast}$.
\end{defn}
We note that \eqref{eqn:opt} is equivalent to the linear program,
\EQ{
\label{eqn:OptLP}
\begin{aligned}
\max_{\lambda\ge0,\,\beta\in\R_+^\cA}\quad
&\lambda\\
\text{s.t.}\quad
&\lambda\le
\min\left\{
\alpha_I\sum_{a\in\cA}a_1\beta_a,\,
\alpha_J\sum_{a\in\cA}a_2\beta_a
\right\},\\
&\sum_{a\in\cA}T(a)\beta_a\le1.
\end{aligned}
}

We provide a detailed discussion of the LP formulation and derivation  of the scheduling policy in section ~\ref{sec:LPPolicy}.
\begin{thm}
\label{thm:UB} 
Consider $\lambda^\ast$ and $F$ from Definition \ref{defn:LP}. 
Let iteration time $T$ be a continuous function of prefill and decode tokens. 
Then $F$ is closed, convex, and bounded, and the system cannot be stable under any stationary scheduling policy $\pi$, if $\lambda> \lambda^\ast$. 
\end{thm}
\begin{proof}
Please see Appendix \ref{app:ProofUB}.
\end{proof}
\section{Special case: gometric input and output token distribution}

In this section, we consider the special case when the distribution of the number of  input and output tokens is geometric. 
From the memoryless property of the geometric distribution, it follows that the remaining input and output tokens are geometric for each prompt with the same success parameter. 
\begin{lem}
\label{lem:NumPrompts} 
Let $\cA_k(\ell) \subseteq \cX_k$ be the subset of first $\ell$ elements of $\cX_k$. 
We denote $S_{k,\ell} \triangleq \sum_{n \in \cA_k(\ell)} W_{k,n}$. 
Then $S_{k,\ell}$ is a negative binomial random variable with parameters $(\ell, \alpha_I)$, mean $\E S_{k,\ell}= \ell/\alpha_I$, and probability mass function defined for all $r \ge \ell$,  
\EQ{
P\set{S_{k,\ell}= r} = \binom{r-1}{\ell - 1}(1-\alpha_I)^{r-\ell}\alpha_I^\ell.
} 
\end{lem}
\begin{proof}
The proof is in Appendix \ref{app:ProofNumPrompts}. 
\end{proof}
\begin{lem} 
\label{lem:PrefComp}
Under FCFS token assignment for prefill as in Example \ref{exmp:FCFSTA}, the number of prompts $\zeta_k$ completing prefill in iteration $k$ is a random variable, 
and its conditional expectation, given the number of input tokens scheduled for prefill, is 
\EQN{
\label{eqn:CdnMeanNumPrefCompl}
\E[\zeta_k\mid \norm{P_k}_1] = \alpha_I\norm{P_k}_1.
} 
The conditional second moment of $\zeta_k$ given the number of input tokens scheduled for prefill is 
\EQN{
\label{eqn:CdnSecMomNumPrefCompl}
\E[\zeta_k^2\mid \norm{P_k}_1] = \alpha_I\norm{P_k}_1(\alpha_I\norm{P_k}_1+1-\alpha_I).
}
\end{lem}
\begin{proof} 
Please see Appendix \ref{app:ProofPrefComp}.
\end{proof}

\begin{lem} 
\label{lem:DecComp}
The number of decode completions $Z_k$ in each GPU iteration $k$ conditioned on the decode batch size $D_k$ is a Binomial random variable with parameters $(D_k, \alpha_J)$.
\end{lem}
\begin{proof}
Proof is in Appendix \ref{app:ProofDecComp}. 
\end{proof}
\begin{prop}
\label{prop:MC}
For any stationary scheduling policy $\pi = \tau\circ\sigma$ for coarse scheduling $\sigma$ and FCFS token assignment policy $\tau$, the number of tokens in the waiting and the running queues form a Markov chain.
\end{prop}
\begin{proof}
Proof is in Appendix \ref{app:ProofMC}. 
\end{proof}
\begin{defn} 
\label{defn:NominalCoarseMap}
Consider state $(W_{k-1}, R_{k-1})$ in GPU iteration $k$.  
For a nominal action $(A_{k,1}, A_{k,2}) \in \cA$, we can define a feasible action $(\norm{P_k}_1, D_k)$ in the following.
The size of decode batch is 
\EQ{
D_k \triangleq A_{k,2}\wedge Y_{k-1}. 
} 
The number of prefill tokens is 
\EQ{
\norm{P_k}_1  \triangleq 
\begin{cases}
 A_{k,1}\wedge \norm{W_{k-1}}_1,& Y_{k-1} < M,\\
0 ,& Y_{k-1} = M.
\end{cases}
}
We denote this mapping $a \mapsto (\norm{p}_1, d)$ by $\eta$. 
For any token assignment policy $\tau$, we obtain a stationary scheduling policy $\tau \circ \eta$ that maps a nominal action to a feasible action for each state. 
\end{defn}
\begin{defn}
\label{defn:StochPolicy}
For $\beta^\ast$ defined in Definition \ref{defn:LP}, we define $\nu \in \cM(\cA)$ such that for each $a \in \cA$, 
\EQN{
\label{eqn:NominalActionDist}
\nu_a \triangleq \frac{\beta^\ast_a}{\sum_{b \in \cA}\beta^\ast_b}.
}  
We define the mean of GPU iteration time and mean of actions under distribution $\nu$ as 
\meqn{2}{
\label{eqn:NominalMeans}
&\bar T \triangleq \sum_{a \in \cA}T(a)\nu_a,&&\bar a \triangleq \sum_{a \in \cA}a\nu_a.
}
We define a stochastic policy that selects \iid \emph{nominal} action $A_k$ in each iteration $k$, with common probability mass function $\nu$. 
Composing this random nominal action with the nominal-to-coarse action map $\eta$ of Definition \ref{defn:NominalCoarseMap} and any work-conserving token assignment policy $\tau$, we obtain a random stationary scheduling policy $\Pi$. 
\end{defn}
\begin{rem}
\label{rem:NominalMeans}
For distribution $\nu$ defined in \eqref{eqn:NominalActionDist} and mean $\bar T$ defined in \eqref{eqn:NominalMeans}, it follows from the definition of linear program and its solution $(\lambda^\ast, \beta^\ast)$ in Definition \ref{defn:LP}, that 
\meqn{2}{
\label{eqn:NominalMeansAux1}
&\bar T = \frac{1}{\sum_{a \in \cA}\beta^\ast_a},&&d_{\lambda^\ast} \bar T \le \bar a. 
} 
\end{rem}
\begin{thm}
\label{thm:Stability} 
Let GPU iteration time be a continuous and nondecreasing function of coarse actions, the number of input and output tokens be geometrically distributed, and the running queue is allowed to grow arbitrarily large, then the system is stable under stochastic scheduling policy $\Pi$ defined in Definition \ref{defn:StochPolicy} for every arrival rate $\lambda < \lambda^\ast$. 
\end{thm}
\begin{proof}
Please see Appendix \ref{app:ProofStability}.
\end{proof}
\section{vLLm characterization}
\label{sec:Charac}
We empirically characterize a vLLM inference-serving system to quantify the dependence of
GPU iteration time on batch size and composition. Our goal is to determine the optimal
solution to Problem \ref{prob:p1}.
Specifically, we are interested in obtaining the system parameters $(c_p, t_p)$ for the prefill, $(c_d, t_d)$ for decode, and $(c_h, t_p', t_d')$ for the hybrid batch with simultaneous prefill and decode.
\subsection{System setup}
We carry out our experiments on a virtual machine with 22 vCPUs of AMD EPYC 7643 processor and 120 GB of system RAM.
The VM is equipped with a single NVIDIA A100-SXM4 GPU with 80GB VRAM.
All measurements were obtained with the GPU core frequency pinned to 1200 MHz for consistency and reproducibility.
We used a development build of vLLM V1 (version 0.12.1.dev28), NVIDIA driver version 580.178.04 and the CUDA library version 13.2.

\subsection{Models and workloads}
We run inference on Qwen-3-8B-Base~\cite{yang2025qwen3} and IBM Granite-3.3-8B-Base~\cite{granite3}, approximately 8B-parameter models, using the vLLM inference server.
Both models are served via vLLM's OpenAI-compatible API endpoint.

We conduct characterization on two datasets: LMSYS-Chat-1M~\cite{lmsyschat1m}, and OpenChat ShareGPT4~\cite{wang2024openchat,sharegpt4}.
LMSYS-Chat-1M is a dataset containing one million conversations, collected from real-world interactions with $25$ state-of-the-art LLMs.
OpenChat ShareGPT4 is a collection of $6,205$ cleaned and filtered multi-round conversation data generated by GPT-4.
The workloads exhibit varying sequence lengths and non-geometric distributions, enabling us to evaluate our proposed scheduling policy in a realistic setting.
The workload parameters (using the respective tokenizers of IBM Granite-3.3-8B-Base and Qwen3-8B-Base) are listed in Table \ref{tab:workload-stats}, where each row corresponds to a single round of conversation. 
%
\begin{table}[t]
\centering
\caption{Mean input/output (I/O) token lengths by workload and model.}
\label{tab:workload-stats}
\footnotesize
\setlength{\tabcolsep}{4pt}
\renewcommand{\arraystretch}{1.1}
\begin{tabular}{lcc}
\hline
\textbf{Dataset} &
\textbf{Granite (I/O)} &
\textbf{Qwen3 (I/O)} \\
\hline
LMSYS-Chat & 90.19 / 203.74 & 79 / 176 \\
ShareGPT-4 & 282 / 446 & 245 / 378 \\
\hline
\end{tabular}
\end{table}

\subsection{Results}
\label{subsec:CharacResults}
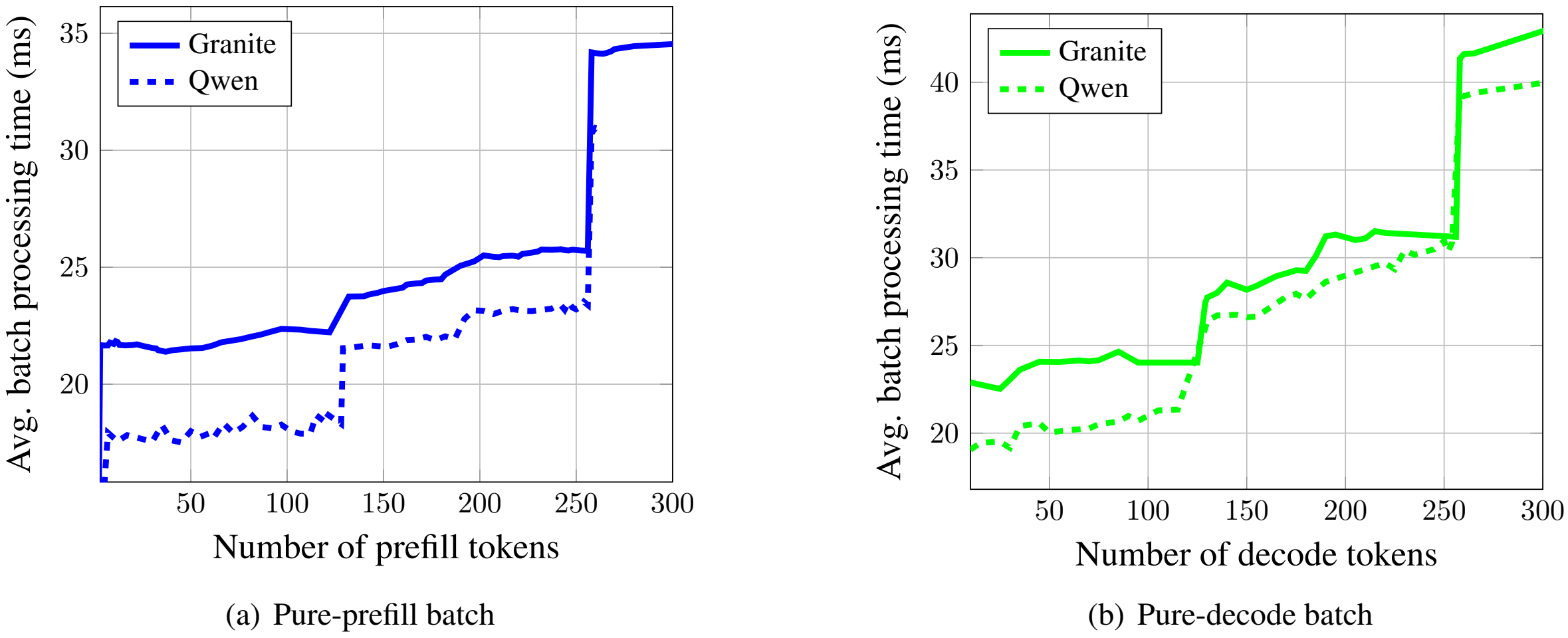
\begin{figure}[ht]
\centering
\subfigure[Pure-prefill batch]{%
\resizebox{0.45\linewidth}{!}{\begin{tikzpicture}[scale=0.8]
\pgfplotsset{every axis ylabel/.append style={font=\large},
	xlabel/.append style={font=\large}}
\pgfplotsset{every tick label/.append style={font=\small}}

\begin{axis}[
xlabel={Number of prefill tokens},
ylabel={Avg. batch processing time (ms)},
xmajorgrids,
ymajorgrids,
xmin = 3,
xmax= 300,
legend entries={Granite, Qwen},
legend style = {legend pos = north west, nodes=right, font=\small},
title = { }
]

\addplot[
color= blue,
solid,
line width=2pt,
every mark/.append style={solid},
]
coordinates {

(2,13.0808)
(3,21.6708)
(4,21.6626)
(5,21.6543)
(7,21.6552)
(8,21.7789)
(10,21.7220)
(11,21.8361)
(12,21.8045)
(13,21.6754)
(16,21.6590)
(20,21.6739)
(22,21.7031)
(24,21.6604)
(26,21.6192)
(30,21.5485)
(32,21.5302)
(33,21.4558)
(37,21.3862)
(40,21.4460)
(45,21.4880)
(50,21.5307)
(56,21.5464)
(61,21.6455)
(66,21.7939)
(76,21.9261)
(81,22.0267)
(86,22.1134)
(92,22.2537)
(97,22.3633)
(107,22.3314)
(112,22.2804)
(117,22.2493)
(122,22.2182)
(132,23.7487)
(137,23.7527)
(140,23.7567)
(142,23.8255)
(147,23.9094)
(150,23.9842)
(160,24.1267)
(162,24.2597)
(167,24.3081)
(170,24.3259)
(172,24.4314)
(177,24.4754)
(180,24.4859)
(182,24.6827)
(187,24.9243)
(190,25.0664)
(197,25.2473)
(200,25.4011)
(202,25.5068)
(207,25.4468)
(210,25.4314)
(212,25.4751)
(217,25.4950)
(220,25.4504)
(222,25.5674)
(227,25.6261)
(230,25.6705)
(232,25.7553)
(237,25.7443)
(240,25.7553)
(242,25.7705)
(244,25.7307)
(246,25.7143)
(248,25.7505)
(250,25.7343)
(252,25.7178)
(256,25.7013)
(258,34.1846)
(260,34.1579)
(262,34.1312)
(264,34.1227)
(266,34.1669)
(268,34.2241)
(270,34.3278)
(280,34.4488)
(310,34.5814)
(370,34.7140)
(400,44.8414)
(430,45.1395)
(460,45.4375)
(490,45.6505)
(500,45.8247)
(502,45.8584)
(504,45.8923)
(506,45.8806)
(508,45.9017)
(510,45.8865)
(512,45.8713)
(514,57.3543)
(516,57.4500)
(518,57.5456)
(520,57.6271)
(522,57.6654)
(524,57.6455)
(526,57.6358)
(528,57.6593)
(530,57.7551)
(550,57.9397)
(580,58.2207)
(600,58.5018)

};

\addplot[
color= blue,
dashed,
line width=2pt,
every mark/.append style={solid},
]
coordinates {
(2,11.904042)
(7,17.924266)
(12,17.560297)
(17,17.823418)
(30,17.544522)
(35,18.245474)
(40,17.599349)
(45,17.511698)
(50,17.990882)
(55,17.751882)
(60,17.913279)
(62,17.726055)
(67,18.327556)
(72,17.916779)
(77,18.182147)
(82,18.646528)
(87,18.168481)
(92,18.120092)
(97,18.268363)
(102,17.989369)
(107,17.887261)
(112,17.883523)
(115,18.68)
(119,18.43)
(120,18.76)
(128,18.3)
(129,21.54)
(132,21.55294)
(137,21.604435)
(142,21.664712)
(147,21.627016)
(152,21.600857)
(157,21.711046)
(162,21.885355)
(167,21.906757)
(172,22.025075)
(177,21.88531)
(182,22.045136)
(187,21.930292)
(192,22.791599)
(197,23.159881)
(202,23.13292)
(207,22.996827)
(212,23.136214)
(217,23.212035)
(222,23.133849)
(227,23.124611)
(232,23.180131)
(237,23.225347)
(240,23.348496)
(242,23.383219)
(244,23.180316)
(246,23.507344)
(248,23.277025)
(250,23.198445)
(252,23.292625)
(254,23.523159)
(256,23.388372)
(258,30.733001)
(260,30.957615)
(262,30.922839)
};

\end{axis}
\end{tikzpicture}}%
\label{fig:pure-prefill-time}
}%
\hfill
\subfigure[Pure-decode batch]{%
\resizebox{0.45\linewidth}{!}{\begin{tikzpicture}[scale=0.8]
\pgfplotsset{every axis ylabel/.append style={font=\large},
	xlabel/.append style={font=\large}}
\pgfplotsset{every tick label/.append style={font=\small}}

\begin{axis}[
xlabel={Number of decode tokens},
ylabel={Avg. batch processing time (ms)},
xmajorgrids,
ymajorgrids,
xmin=10,
xmax= 300,
legend entries={Granite, Qwen},
legend style = {legend pos = north west, nodes=right, font=\small},
title = { }
]

\addplot[
color= green,
solid,
line width=2pt,
every mark/.append style={solid},
]
coordinates {
(10,22.88840322)
(25,22.5220473)
(30,23.0561185)
(35,23.61161718)
(45,24.072463)
(55,24.05790331)
(65,24.14281905)
(70,24.08912209)
(75,24.16025507)
(85,24.64239285)
(95,24.02001929)
(125,24.02374749)
(129,27.45158601)
(130,27.73658851)
(135,27.99498795)
(140,28.58266936)
(150,28.17542771)
(155,28.40079835)
(165,28.94905985)
(170,29.11065435)
(175,29.28498029)
(180,29.25112989)
(185,30.09528419)
(190,31.21924371)
(195,31.32078546)
(205,31.00599231)
(210,31.09555583)
(215,31.52026244)
(220,31.41383395)
(256,31.189)
(258,41.35325975)
(260,41.60107105)
(265,41.641432)
(315,43.46229646)
(365,45.1012792)
(415,56.12737015)
(465,58.01418942)
(515,70.95100967)
(565,72.44498481)
};

\addplot[
color= green,
dashed,
line width=2pt,
every mark/.append style={solid},
]
coordinates {
(10,19.05748601)
(15,19.44351902)
(20,19.48176031)
(25,19.50316975)
(30,19.16314151)
(35,20.40273685)
(45,20.56277064)
(50,20.02994683)
(60,20.18489381)
(70,20.26159037)
(75,20.51382286)
(85,20.65824626)
(90,20.97856053)
(95,20.70229907)
(105,21.29101175)
(115,21.34791739)
(129,25.99175785)
(130,26.39494527)
(135,26.71014747)
(145,26.74685984)
(150,26.60509849)
(155,26.65043821)
(170,27.76909112)
(175,27.93773988)
(180,27.63553356)
(185,28.17563658)
(190,28.62066932)
(220,29.6977769)
(225,29.3494463)
(230,30.42225892)
(235,30.16347919)
(245,30.48781629)
(250,30.95533826)
(252,30.33474751)
(254,30.86328264)
(258,39.30737791)
(260,39.20126724)
(265,39.38682471)
(315,40.20779886)
(365,41.72291621)
(415,52.96336044)
(465,54.16177768)
(515,66.49395501)
(565,68.19003544)
};

\end{axis}
\end{tikzpicture}}%
\label{fig:pure-decode-time}
}%
\caption{Average execution time of pure prefill and decode batches
as a function of batch size, with LMSYS-Chat workload.}
\label{fig:pure-prefill-decode-time}
\end{figure}

In this section, we present the results of our vLLM characterization.
In Figure \ref{fig:pure-prefill-decode-time}, we present the average execution times for pure prefill and pure decode batches as functions of the number of prefill and decode tokens, respectively, for both the models under the LMSys-Chat-1M workload.

We observe that the execution times of both batch types are piecewise-affine in batch size.
The execution is composed of two components:
(a) positive intercept, which represents the fixed execution overhead,
and (b) slope, which corresponds to the batch size-dependent processing cost. 
For pure-prefill batches, the slope captures the time required to process the input tokens, whereas for pure-decode
batches, it captures not only the incremental time to process the output tokens but also reflects the memory-bandwidth contention and other resource limitations.
We also observe sharp jumps at specific batch sizes in both curves and attribute them to tile quantization, as confirmed by GPU kernel-level profiling. 

\begin{figure}[ht]
\centering
\subfigure[Granite]{%
\resizebox{0.45\linewidth}{!}{\begin{tikzpicture}[scale=0.8]
\pgfplotsset{
    every axis ylabel/.append style={font=\large},
    xlabel/.append style={font=\large},
    every tick label/.append style={font=\small}
}

\begin{axis}[
xlabel={Number of decode tokens ($Z$)},
ylabel={Avg. batch processing time (ms)},
xmajorgrids,
ymajorgrids,
xmin=0,
xmax=256,
legend style={
    at={(0.02,0.98)},
    anchor=north west,
    nodes=right,
    font=\small
},
legend cell align=left,
title={}
]

\addplot[
color=blue,
solid,
line width=2pt,
mark=*,
mark size=1.5pt
]
coordinates {
    (0,25.4)
    (10,26.128711)
    (20,26.239253)
    (30,26.657642)
    (40,27.458634)
    (50,27.454318)
    (61,28.090521)
    (70,28.620160)
    (75,28.922578)
    (83,29.249015)
    (91,29.850073)
    (99,30.711783)
    (107,31.554605)
    (115,32.465262)
    (123,33.266248)
    (131,34.307217)
    (139,35.243198)
    (147,36.094873)
    (156,38.551784)
    (168,39.739313)
    (180,40.937219)
    (192,42.130238)
    (204,42.901268)
    (216,44.555653)
    (224,46.862085)
    (236,47.158337)
    (250,47.921024)
    (255,31.400000)
    (256,31.233000)
};

\end{axis}
\end{tikzpicture}}%
\label{fig:hybrid-time-granite}
}%
\hfill
\subfigure[Qwen]{%
\resizebox{0.45\linewidth}{!}{\begin{tikzpicture}[scale=0.8]
\pgfplotsset{
    every axis ylabel/.append style={font=\large},
    xlabel/.append style={font=\large},
    every tick label/.append style={font=\small}
}

\begin{axis}[
xlabel={Number of decode tokens ($Z$)},
ylabel={Avg. batch processing time (ms)},
xmajorgrids,
ymajorgrids,
xmin=0,
xmax=256,
legend style={
    at={(0.02,0.98)},
    anchor=north west,
    nodes=right,
    font=\small
},
legend cell align=left,
title={}
]

\addplot[
color=blue,
solid,
line width=2pt,
mark=*,
mark size=1.5pt
]
coordinates {
    (0,23)
    (10,24.258694)
    (20,24.110586)
    (30,24.677307)
    (40,25.306599)
    (50,25.441834)
    (60,26.410046)
    (70,26.531916)
    (80,27.234063)
    (90,27.448432)
    (100,27.952981)
    (110,28.567602)
    (119,29.010112)
    (130,30.285710)
    (141,31.767641)
    (150,33.416555)
    (160,34.751849)
    (170,35.387689)
    (180,36.486802)
    (190,37.187817)
    (200,38.338110)
    (210,39.072931)
    (220,40.219920)
    (224,40.637522)
    (228,40.794833)
    (240,41.458336)
    (243,42.515167)
    (248,46.261280)
    (254,46.275105)
    (256,30.1)
};

\end{axis}
\end{tikzpicture}}%
\label{fig:hybrid-time-qwen}
}%
\caption{Average execution time as a function of decode tokens for batches with fixed token budget, $C = 256$, on both models.}
\label{fig:hybrid-time-lmsys}
\end{figure}
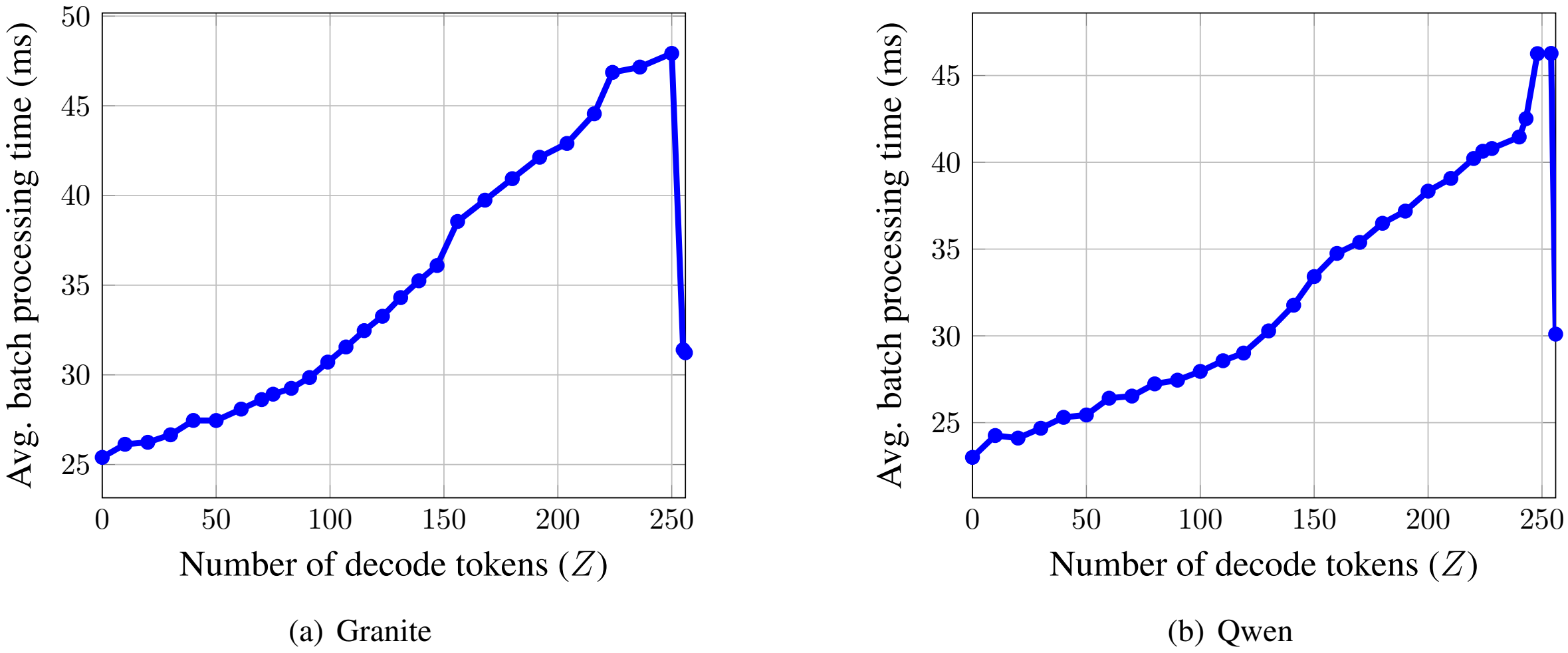

Figure \ref{fig:hybrid-time-lmsys} depicts the execution time of hybrid batches as a function of varying composition, for a fixed token budget. 
We observe that the time varies significantly with the batch composition, i.e., the ratio of prefill to decode tokens.
The execution time increases with the ratio of decode tokens in the batch. This implies that both token types incur different marginal processing costs when batched together.
An important point to note is the behavior of hybrid batches comprising a single prefill token. Their execution time is comparable to that of pure-decode batches, since vLLM treats a single prefill token as a decode token.

The results highlight three distinct regimes: pure-prefill, pure-decode, and hybrid, in which execution time depends explicitly on the composition.
These observations motivate the development of a composition-dependent iteration-time model, with separate parameters for each execution regime.
To ensure analytical tractability,
we adopt a single-region affine approximation for each batch type, although the results show piecewise-affine behavior as a function of batch size.

\subsection{Iteration time} 
Guided by the characterization results, we distinguish three execution regions based on the batch compositon.
A batch consisting of more than one prefill token and one or more decode tokens is referred to as a \emph{hybrid} batch.  
When the batch consists of zero or one prefill token and nonzero decode tokens, we refer to it as a \emph{pure decode} batch. 
This reflects the observed behavior of single prefill token batches in Section \ref{subsec:CharacResults}. 
Lastly, when the batch consists of zero decode tokens, we refer to it as a \emph{pure prefill} batch. 
We model the time required to generate a hybrid batch of $\norm{P_k}_1$  prefill tokens and $D_k$ decode tokens by an affine function of $(\norm{P_k}_1, D_k)$, 
where separate coefficients capture the marginal processing costs of each token type.  
\begin{defn}
\label{defn:AffineIterTime}
Given state $(W_{k-1}, R_{k-1}) = (w,r)$ and action $a \in \cC(w,r)$, we define the $k$th  GPU iteration
duration when $a_1 + a_2> 0$ as
\EQN{
\label{eqn:IterTime}
T_k \triangleq
\begin{cases}
c_p+t_p a_1,  & a_2 = 0,  \\
c_d+t_d (a_1+a_2),  &a_1 \in \set{0,1}, a_2 > 0\\
c_h+t_d^\prime a_2+t_p^\prime a_1,  &\text{otherwise},
\end{cases}
}
where $c_p$, $c_d$, and $c_h$ correspond to the fixed execution overheads of the respective regimes.
The marginal processing costs are encompassed in $t_p$, $t_d$, $t_p^\prime$, and $t_d^\prime$.

When there are no prefill and decode tokens, the GPU iteration time can be approximated to be zero. 
Further, the following conditions hold for parameters in \eqref{eqn:IterTime}, which were observed in the characterization results,
\meqn{3}{
\label{eqn:IterTimeParamCond}
&c_h < c_d = c_p, && t_d\wedge t^\prime_p > t_p,&& t^\prime_d > t^\prime_p\vee t_d.
} 
\end{defn}
\begin{rem}
\label{rem:IterTimeBehav}
From the form of iteration time as a function of prefill and decode tokens $(\norm{p}_1, d)$ in \eqref{eqn:IterTime} and the observations in \eqref{eqn:IterTimeParamCond}, it follows that the iteration time $T(\norm{p}_1, d)$ for pure prefill batch is lower than a pure decode batch with equal number of tokens.  
We also observe that when the hybrid batch size is smaller than a threshold, the corresponding GPU iteration time is smaller than that for a pure prefill batch with an equal number of tokens. 
After this threshold, the GPU iteration time is smaller for the pure prefill batch. 
\end{rem}
\section{Experimental Results}

In this section, we present the experimental results obtained using the workloads, models, and system setup described in the previous section.
Our objective is to evaluate the performance of our proposed scheduling policy against the default vLLM scheduler across different workloads and models.
We achieve this by comparing the key performance metrics, including throughput and prompt completion time, where
throughput is computed as the average number of prompts completed per unit time, and prompt completion time including time-to-first-token (TTFT) and time-between-tokens (TBT).

\subsection{Scheduler implementation}
\label{sec:LPPolicy}
After each GPU iteration, the scheduler selects the head-of-line (HOL) prompt from the waiting queue to start prefill, subject to available compute resources. 
The selected prompt is moved from the waiting queue to the running queue.
Once the prefill is completed, the prompt remains in the running queue for subsequent decoding iterations. When the prompt processing is complete, the KV cache memory is freed.

The default vLLM scheduler prioritizes decoding and performs partial prefill only when resources become available after decoding allocation has completed. We implement our proposed scheduling policy, defined earlier in Definition \ref{defn:StochPolicy}, by modifying the \verb|_schedule_default| method in \verb|vllm/core/scheduler.py|.
The scheduler first solves the linear program in Equation \eqref{eqn:OptLP} during initialization to obtain the nominal action distribution $\nu$. 
The fixed inputs to the LP solver are the average number of input tokens per request, the average number of output tokens per request, all feasible actions/prefill-decode combinations, and their estimated execution time. 
The output of the solver is the optimal action execution frequency per unit time, $\beta^\ast$, which is used to compute the nominal action distribution $\nu$ using Equation \ref{eqn:NominalActionDist}. 
At the beginning of each scheduling decision epoch, the scheduler samples an action $(\norm{P_k}_1, D_k)$ independently from the distribution $\nu$. 
The sampled action is then mapped to a feasible allocation based on the current system state and a work-conserving token assignment policy $\tau$. 
Together, these steps define our stochastic stationary scheduling policy.

We use the same model, workload, token budget, and maximum number of concurrent prefilled prompts when comparing the two schedulers.
We measure prefill and decode times by logging timestamps for scheduling and processing events within the core inference engine.
Upon invocation of the scheduler, we log its decision (prefill/decode), batch size, and timestamp.
We also log the timestamp when the worker (GPU kernel) returns the tokens for the current batch.

\subsection{Results}

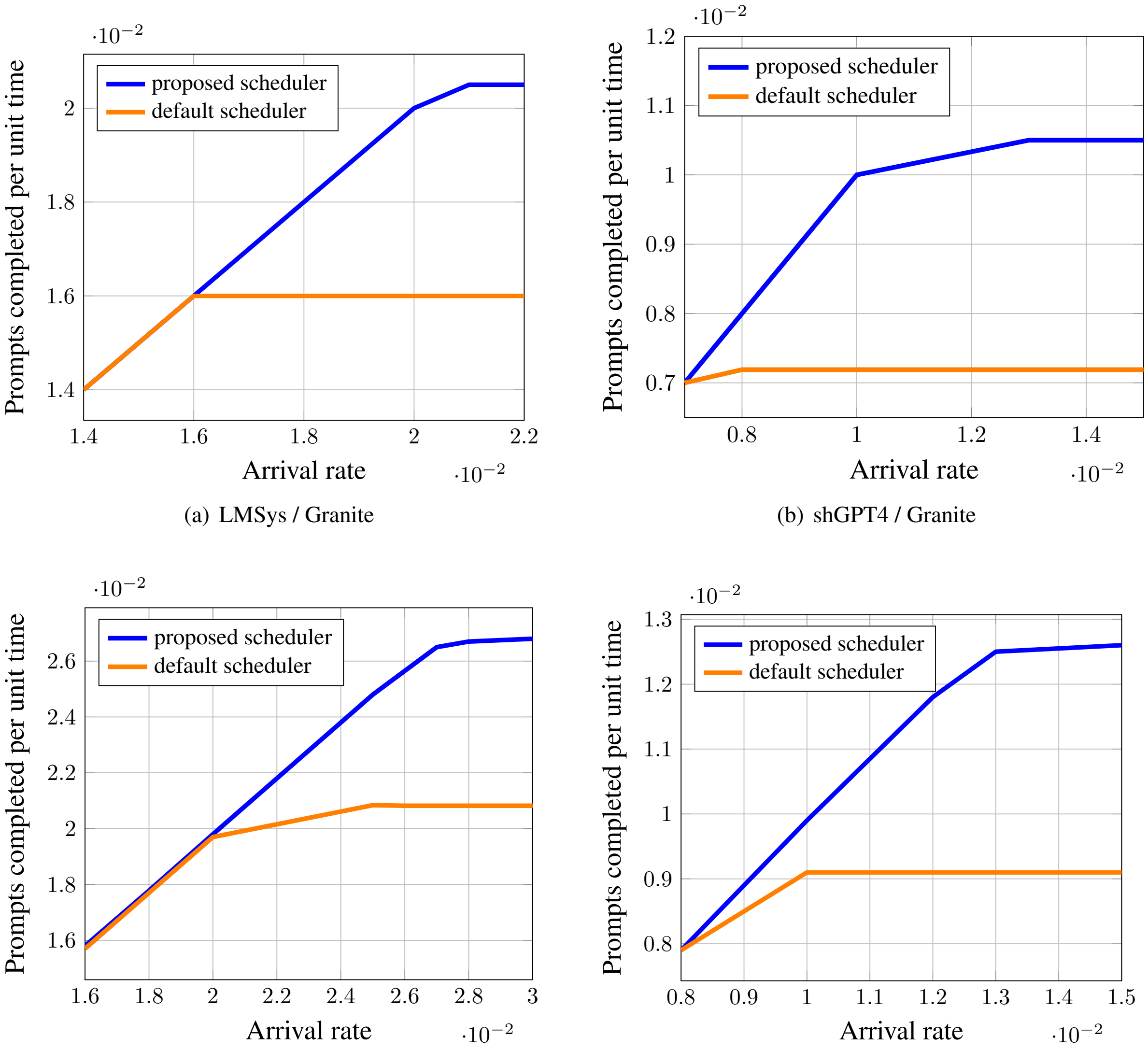
\begin{figure}[t]
\centering
\subfigure[LMSys / Granite]{%
    \resizebox{0.48\columnwidth}{!}{%
        \begin{tikzpicture}[scale=0.8]
\pgfplotsset{every axis ylabel/.append style={font=\large},
	xlabel/.append style={font=\large}}
\pgfplotsset{every tick label/.append style={font=\small}}

\begin{axis}[
xlabel={Arrival rate},
ylabel={Prompts completed per unit time},
xmajorgrids,
ymajorgrids,
xmin=0.014,
xmax=0.022,
legend entries={proposed scheduler, default scheduler},
legend style = {legend pos = north west, nodes=right, font=\small},
title = { }
]

\addplot[
color= blue,
line width=2pt,
every mark/.append style={solid},
]
coordinates {
(0.014,0.014)
(0.015,0.015)
(0.016,0.016)
(0.018,0.018)
(0.019,0.019)
(0.02,0.02)
(0.021,0.0205)
(0.022,0.0205)
};

\addplot[
color= orange,
line width=2pt,
every mark/.append style={solid},
]
coordinates {
(0.014,0.014)
(0.015,0.015)
(0.016,0.016)
(0.018,0.016)
(0.02,0.016)
(0.021,0.016)
(0.022,0.016)
};

\end{axis}
\end{tikzpicture}}%
    \label{fig:thpt-lmsys-granite}
}%
\hfill
\subfigure[shGPT4 / Granite]{%
    \resizebox{0.48\columnwidth}{!}{%
        \begin{tikzpicture}[scale=0.8]
\pgfplotsset{every axis ylabel/.append style={font=\large},
	xlabel/.append style={font=\large}}
\pgfplotsset{every tick label/.append style={font=\small}}

\begin{axis}[
xlabel={Arrival rate},
ylabel={Prompts completed per unit time},
xmajorgrids,
ymajorgrids,
xmin=0.007,
xmax=0.015,
ymax=0.012,
legend entries={proposed scheduler, default scheduler},
legend style = {legend pos = north west, nodes=right, font=\small},
title = { }
]

\addplot[
color= blue,
line width=2pt,
every mark/.append style={solid},
]
coordinates {
(0.007,0.007)
(0.008, 0.008)
(0.009, 0.009)
(0.010, 0.010)
(0.013, 0.0105)
(0.015,0.0105)
};

\addplot[
color= orange,
line width=2pt,
every mark/.append style={solid},
]
coordinates {
(0.007,0.007)
(0.008, 0.00719)
(0.009, 0.00719)
(0.010, 0.00719)
(0.013, 0.00719)
(0.015,0.00719)
};

\end{axis}
\end{tikzpicture}}%
    \label{fig:thpt-shgpt-granite}
}%

\vspace{0.3cm}

\subfigure[LMSys / Qwen]{%
    \resizebox{0.48\columnwidth}{!}{%
        \begin{tikzpicture}[scale=0.8]
\pgfplotsset{every axis ylabel/.append style={font=\large},
	xlabel/.append style={font=\large}}
\pgfplotsset{every tick label/.append style={font=\small}}

\begin{axis}[
xlabel={Arrival rate},
ylabel={Prompts completed per unit time},
xmajorgrids,
ymajorgrids,
xmin=0.016,
xmax=0.03,
legend entries={proposed scheduler, default scheduler},
legend style = {legend pos = north west, nodes=right, font=\small},
title = { }
]

\addplot[
color= blue,
line width=2pt,
every mark/.append style={solid},
]
coordinates {
(0.016,0.0158)
(0.018,0.01778)
(0.02,0.0198)
(0.025,0.0248)
(0.027,0.0265)
(0.028,0.0267)
(0.03,0.0268)
};

\addplot[
color= orange,
line width=2pt,
every mark/.append style={solid},
]
coordinates {
(0.016,0.0157)
(0.018,0.0177)
(0.02,0.0197)
(0.025,0.02084)
(0.026,0.02082)
(0.03,0.02082)
};

\end{axis}
\end{tikzpicture}}%
    \label{fig:thpt-lmsys-qwen}
}%
\hfill
\subfigure[shGPT4 / Qwen]{%
    \resizebox{0.48\columnwidth}{!}{%
        \begin{tikzpicture}[scale=0.8]
\pgfplotsset{every axis ylabel/.append style={font=\large},
	xlabel/.append style={font=\large}}
\pgfplotsset{every tick label/.append style={font=\small}}

\begin{axis}[
xlabel={Arrival rate},
ylabel={Prompts completed per unit time},
xmajorgrids,
ymajorgrids,
xmin=0.008,
xmax=0.015,
legend entries={proposed scheduler, default scheduler},
legend style = {legend pos = north west, nodes=right, font=\small},
title = { }
]

\addplot[
color= blue,
line width=2pt,
every mark/.append style={solid},
]
coordinates {
(0.008,0.0079)
(0.010,0.0099)
(0.012,0.0118)
(0.013,0.0125)
(0.015,0.0126)
};

\addplot[
color= orange,
line width=2pt,
every mark/.append style={solid},
]
coordinates {
(0.008,0.0079)
(0.010,0.0091)
(0.012,0.0091)
(0.013,0.0091)
(0.015,0.0091)
};

\end{axis}
\end{tikzpicture}}%
    \label{fig:thpt-shgpt-qwen}
}%
\caption{Comparison of the throughput achieved under the proposed and default
schedulers for varying arrival rates for different
workload and model combinations.}
\label{fig:throughput-comparison}
\end{figure}

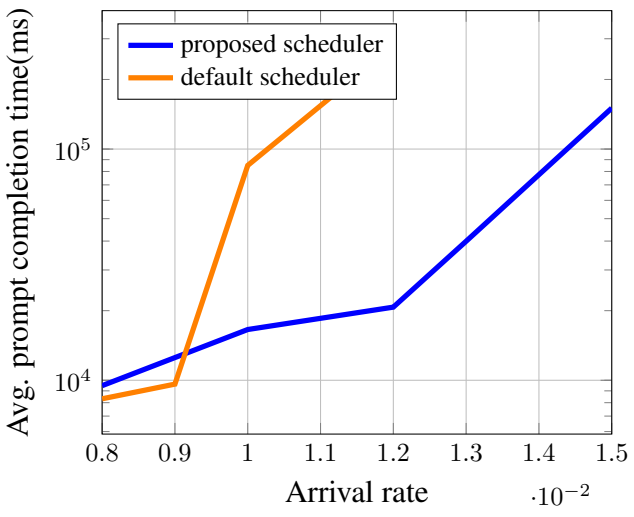
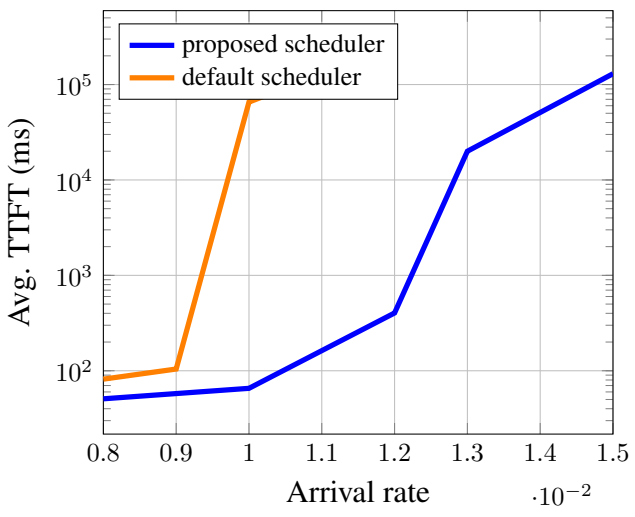
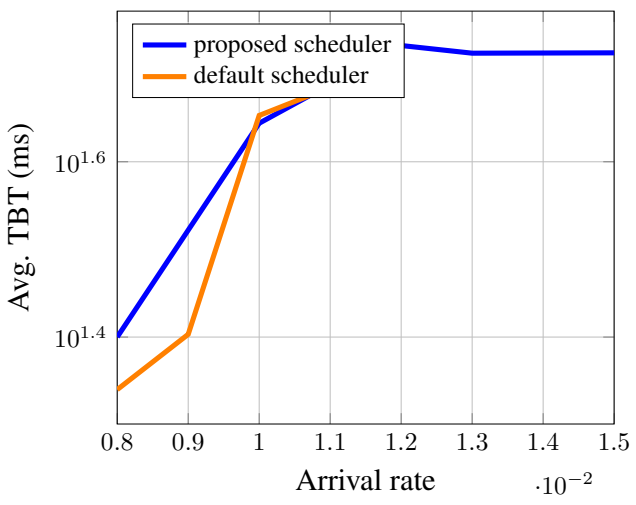
\begin{figure*}[t]
\centering


\vspace{0.4cm}

\subfigure[Completion time]{%
    \resizebox{0.27\textwidth}{!}{%
        \begin{tikzpicture}[scale=0.8]
\pgfplotsset{every axis ylabel/.append style={font=\large},
	xlabel/.append style={font=\large}}
\pgfplotsset{every tick label/.append style={font=\small}}

\begin{axis}[
xlabel={Arrival rate},
ylabel={Avg. prompt completion time(ms)},
xmajorgrids,
ymajorgrids,
ymode=log,
log basis y=10,
xmin=0.008,
xmax=0.015,
legend entries={proposed scheduler, default scheduler},
legend style = {legend pos = north west, nodes=right, font=\small},
title = { }
]

\addplot[
color= blue,
line width=2pt,
every mark/.append style={solid},
]
coordinates {
(0.008,9479)
(0.010,16578)
(0.012,20718)
(0.013,39942)
(0.015,150318)
};

\addplot[
color= orange,
line width=2pt,
every mark/.append style={solid},
]
coordinates {
(0.008,8316)
(0.009,9624)
(0.010,84970)
(0.012,279319)
};

\end{axis}
\end{tikzpicture}}%
    \label{fig:shgpt-qwen-e2e}
}%
\hfill
\subfigure[TTFT]{%
    \resizebox{0.27\textwidth}{!}{%
        \begin{tikzpicture}[scale=0.8]
\pgfplotsset{every axis ylabel/.append style={font=\large},
	xlabel/.append style={font=\large}}
\pgfplotsset{every tick label/.append style={font=\small}}

\begin{axis}[
xlabel={Arrival rate},
ylabel={Avg. TTFT (ms)},
xmajorgrids,
ymajorgrids,
ymode=log,
log basis y=10,
xmin=0.008,
xmax=0.015,
legend entries={proposed scheduler, default scheduler},
legend style = {legend pos = north west, nodes=right, font=\small},
title = { }
]

\addplot[
color= blue,
line width=2pt,
every mark/.append style={solid},
]
coordinates {
(0.008,50.82)
(0.010,65.44)
(0.012,403.40)
(0.013,20000)
(0.015,129838)
};

\addplot[
color= orange,
line width=2pt,
every mark/.append style={solid},
]
coordinates {
(0.008,81.70)
(0.009,104.25)
(0.010,65545)
(0.012,253948)
};

\end{axis}
\end{tikzpicture}}%
    \label{fig:shgpt-qwen-ttft}
}%
\hfill
\subfigure[TBT]{%
    \resizebox{0.27\textwidth}{!}{%
        \begin{tikzpicture}[scale=0.8]
\pgfplotsset{every axis ylabel/.append style={font=\large},
	xlabel/.append style={font=\large}}
\pgfplotsset{every tick label/.append style={font=\small}}

\begin{axis}[
xlabel={Arrival rate},
ylabel={Avg. TBT (ms)},
xmajorgrids,
ymajorgrids,
ymode=log,
log basis y=10,
xmin=0.008,
xmax=0.015,
legend entries={proposed scheduler, default scheduler},
legend style = {legend pos =north west, nodes=right, font=\small},
title = { }
]

\addplot[
color= blue,
line width=2pt,
every mark/.append style={solid},
]
coordinates {
(0.008,25.12)
(0.010,44.05)
(0.012,54.03)
(0.013,52.95)
(0.015,53)
};

\addplot[
color= orange,
line width=2pt,
every mark/.append style={solid},
]
coordinates {
(0.008,21.88)
(0.009,25.3)
(0.010,44.96)
(0.012,52.09)
};

\end{axis}
\end{tikzpicture}}%
    \label{fig:shgpt-qwen-tbt}
}%

\caption{Performance comparison of the proposed and default vLLM schedulers under varying arrival rates for shGPT4 workload on Qwen model.}
\label{fig:qwen-completion-time}
\end{figure*}

In Figure \ref{fig:throughput-comparison}, we plot throughput, or prompts completed per unit time, as a function of increasing arrival rates, obtained under our proposed policy and the default vLLM policy.
Within the stability region, the long-run throughput and arrival rates are equal.
Both policies perform well within their respective stability regions, but differ in their maximum sustainable loads. 
We illustrate the results for the two workloads on the Granite model: (a) LMSYS in Figure \ref{fig:thpt-lmsys-granite} and (b) ShareGPT4 in Figure \ref{fig:thpt-shgpt-granite}.  
We observe an initial increase in throughput with arrival rates for both schedulers, where the throughput saturates
earlier for the default policy. 
Still, the proposed scheduler continues to achieve higher throughput over the evaluated range. 
We observed a similar trend for Qwen across both workloads in Figures \ref{fig:thpt-lmsys-qwen} and \ref{fig:thpt-shgpt-qwen}. 

These results indicate that the scheduling policy derived from our analytical framework results in actual gains when implemented in vLLM. We attribute these gains to the explicit control of prefill and decode allocation, in contrast to the decode-prioritized default scheduler.
In Table \ref{tab:throughput-comparison}, we showcase the percentage improvement achieved by our proposed scheduling policy relative to the default scheduler.

\begin{table}[t]
\centering
\caption{Comparison of experimentally observed maximum sustainable arrival rates (in requests/s) under both schedulers.}
\label{tab:throughput-comparison}
\resizebox{\columnwidth}{!}{%
\begin{tabular}{lccc}
\toprule
\textbf{Model / Workload} &
\textbf{vLLM scheduler} &
\textbf{Proposed scheduler} &
\textbf{\% age gain} \\
\midrule
Granite / LMSYS     & 16 & 20.5  & 28.13 \\
Qwen / LMSYS        & 20.8 & 26.8  & 28.85   \\
Granite / ShareGPT4 & 7.19 & 10.81   & 50.45  \\
Qwen / ShareGPT4    & 9.1 & 12.6 & 38.46   \\
\bottomrule
\end{tabular}%
}
\end{table}


Our main objective is to maximize system throughput, not latency. However, we evaluate the average prompt completion time and its components to understand the implications of our policy.
Figure \ref{fig:qwen-completion-time} compares the results for average prompt completion time, time-to-first-token (TTFT), and time-between-tokens (TBT) for the ShareGPT4 workload on the Qwen model. 
We observe that all three time metrics show a sharp increase when arrival rates exceed the stability region, for both the schedulers.  
Since the stability region for the proposed scheduler is larger than that for the default scheduler, the proposed policy is able to keep the time metrics small for a longer range of arrival rates.  

We observe that the proposed scheduler achieves a lower TTFT than the default, with the improvement becoming more pronounced at higher arrival rates. 
This behavior stems from the fact that our policy reduces the waiting time for newly arriving requests by consciously choosing the optimal batch composition, whereas the decode-prioritizing default scheduler experiences a sharp increase in TTFT due to prefill starvation. 
However, this improvement is accompanied by a larger time-between-tokens (TBT), since fewer resources are available for decoding during each iteration. 
The combined effect of TTFT and TBT is reflected in the overall prompt completion time. An important point is that, although our analysis is based on a geometric distribution, the results show that the policy performs well on realistic workloads.

\section{Conclusion and Future Work}
We studied throughput optimization for single-GPU LLM inference with chunked prefills and colocated prefill and decode phases, under an execution-time model that explicitly accounts for batch composition. 
We characterized the stability region via a linear program (LP) that upper-bounds the supportable arrival rate, and constructed a stochastic prefill-decode split-aware scheduling policy that achieves this bound under certain conditions, thereby establishing throughput optimality under our assumptions. 
Experiments on an NVIDIA A100 GPU using vLLM demonstrate up to 50\% higher supportable arrival rates than the default scheduler across the evaluated models and workloads.
Our analysis reveals two key insights. 
First, because the optimal split is governed by the ratio of the mean number of input to output tokens, the optimal batch composition is inherently workload-dependent. 
Second, since token processing costs are higher in the hybrid regime than in a pure prefill or pure decode regime, work-conserving policies that maximize compute budget utilization are suboptimal. 
Our results and the optimality of work-conserving policies established in prior work are thus complementary throughput-optimality statements, each holding under its respective execution-time model.

Our results depend on certain assumptions and modeling choices that bound their scope. 
The split is random and its distribution is computed offline from the mean number of input and output tokens, which remains fixed for all arrival rates; it therefore does not react to traffic bursts or deviations from the assumed input-to-output ratio. 
Additionally, while our proposed policy is theoretically shown to be stable under geometrically distributed input and output lengths, our experiments use real workloads where this assumption does not hold and still demonstrate gains. 
Nonetheless, formal theoretical optimality remains contingent on this geometric distribution assumption. 
Finally, the execution-time model omits the attention-layer cost that scales with KV-cache occupancy and context length. 
Consequently, the calibration is specific to the GPU, model, and serving configuration, and may lose accuracy for very long contexts or exceptionally large batches. 

These limitations suggest several promising directions for future work. 
Because our approach currently utilizes a single split distribution computed offline, an adaptive policy that tracks shifting input-to-output token ratios and dynamically re-solves the LP could significantly improve time-to-first-token (TTFT) and time-by-token (TBT) latencies. 
Furthermore, extending the execution-time model to handle long context lengths, and scaling the analysis from a single GPU to disaggregated and multi-GPU settings, represent natural next steps toward designing analytically grounded schedulers for production-scale LLM inference deployments.


\clearpage

\bibliographystyle{IEEEtran}
\bibliography{IEEEabrv,arxiv2027}
%
\newpage

\section{Proofs from Section \ref{sec:Analysis}}
\label{app:ProofsAnalysis}

\subsection{Proof of Lemma \ref{lem:Meas}}
\label{app:ProofMarkov}
For a stationary scheduling $\pi$, the action $(P_k, \cD_k) = \pi(W_{k-1}, R_{k-1})$.  
\begin{compactenum}[(a)]
\item From evolution equations for $\zeta_k$ and $Z_k$ in \eqref{eqn:PrefillCompletions} and \eqref{eqn:DecodeCompletions}, respectively, we observe that both the sequences are adapted to $\sF^\pi_\bullet$. 
\item Further, $T_k = T(\norm{P_k}_1, \abs{\cD_k})$, a function of the action $(P_k, \cD_k) = \pi(W_{k-1}, R_{k-1})$. 
It follows that $T_k$ is $\sF_{k-1}$ measurable for each $k \in \N$, and the corresponding sequence is predictable. 
\item Since $(\cX_{k-1}, \cY_{k-1})$ are $\sF^\pi_{k-1}$ functions of $(W_{k-1}, R_{k-1})$ and $I$ and $J$ are independent and \iid sequences, it follows from the state evolution equations \eqref{eqn:WQEvol} and \eqref{eqn:RQEvol} and  random representation theorem that the evolution of $(W_k,R_k)$ is Markov.
\end{compactenum}

\subsection{Proof of Theorem \ref{thm:UB}}
\label{app:ProofUB}
Since $T$ is continuous, it follows that $G$ is closed, and convexity is straightforward. 
Since $\cA$ is finite, it follows that $G$ is bounded. 
Consider a convergent sequence $z \in F^\N$ with limit $z_0 \triangleq \lim_nz_n$. 
From the definition of $F$, we have a sequence $(\beta_n: n \in \N)$ such that $z_n \in F_{\beta_n}$ for each $n$.  
It can be shown that $(\beta_n: n \in \N)$ is a convergent sequence and we denote the point wise limit as $\beta_0$. Since $G$ is closed, it contains the limit $\beta_0$. 
Taking limits on both sides of equations, we get from the finiteness of $\cA$, that  
\EQ{
z_0 \le \sum_{a \in \cA}a(\beta_0)_a. 
}
It follows that $F$ is closed. 
Further, let $z, z^\prime \in F$. 
Then, there exists $\beta, \beta^\prime \in G$ such that $z \in F_\beta, z^\prime \in F_{\beta^\prime}$. 
For any $\alpha \in [0,1]$, we have $\alpha\beta+(1-\alpha)\beta^\prime \in G$ from the convexity of $G$ and $\alpha z + (1-\alpha)z^\prime \in F_{\alpha\beta+(1-\alpha)\beta^\prime}$ from the definition of $F_\beta$.  
It follows that $F$ is convex. 
From finiteness of $\cA$ and boundedness of $G$, it follows that $F$ is bounded and hence compact.

By the separating hyperplane theorem in Section~2.5.1\cite{boyd2004convex} there exists an arrival rate $\lambda \in \R_+$ such that $d_\lambda \notin F$ and normal vector $\theta \in \R_+^2\setminus\set{(0,0)}$ for separating hyperplane, such that
$
\inner{\theta,d_\lambda}>\sup_{z\in F}\inner{\theta, z}. 
$
For separating hyperplane normal vector $\theta$, we define
$
\gamma_\theta \triangleq \max_{a \in \cA}{\inner{\theta, a}}/{T_a}, 
$
and $a^\ast(\theta) \in \cA$ be a point where the maximum is achieved. 
For the choice of $\beta^\ast(\theta) \triangleq \frac{1}{T_a}\Ind{\set{a^\ast(\theta)}} \in G$, we have 
\EQ{
F_{\beta^\ast(\theta)} = \set{z \in \R_+^2: z \le \frac{a^\ast(\theta)}{T_{a^\ast(\theta)}}}.
} 
It follows that $z^\ast(\theta)\triangleq a^\ast(\theta)/T_{a^\ast(\theta)}  \in F$. 
Therefore,
\begin{equation*}
\inner{\theta,d_\lambda} >\sup_{z\in F}\inner{\theta, z} \ge \inner{\theta, z^\ast(\theta)}=\gamma_\theta. 
\end{equation*}
In other words, there exists $\delta>0$ such that $\inner{\theta,d_\lambda} = \gamma_\theta+\delta$. 
We fix a stationary scheduling policy $\pi$ and define the Lyapunov function $V: (\cW\times\cR)\to \R_+$ as 
\EQ{
V(w,r) \triangleq \inner{\theta, (\norm{w}_1,\norm{r}_1)}.
}
From the time evolution of waiting queue in \eqref{eqn:WQEvol} and counting process for all input tokens in \eqref{eqn:InOutTokenCts}, we get 
\EQN{
\label{eqn:RITEvol}
\norm{W_k}_1 = \norm{W_{k-1}}_1 - \norm{P_k}_1 + N^I_k - N^I_{k-1}. 
}
Similarly, from the time evolution of running queue in \eqref{eqn:RQEvol} and counting process for all output tokens in \eqref{eqn:InOutTokenCts}, we get 
\EQN{
\label{eqn:ROTEvol}
\norm{R_k}_1 = \norm{R_{k-1}}_1 - D_k + N^J_k - N^J_{k-1}. 
}
With some abuse of notation, we denote $V_k \triangleq V(W_k, R_k)$. 
From time evolution of remaining input and output tokens in \eqref{eqn:RITEvol} and \eqref{eqn:ROTEvol}, linearity of Lyapunov function $V$, definition of $V_k$, and telescopic sum over all $j \in [k]$ we get 
\EQN{
\label{eqn:AuxDiffLyap}
V_k 
=  \inner{\theta, (N^I_k, N^J_k)} - \inner{\theta, \Big(\sum_{j=1}^k\norm{P_j}_1, \sum_{j=1}^kD_j\Big)}.
}
From elementary renewal theorem \cite[Theorem]{} applied to counting processes $N^I, N^J$, we observe the following almost sure equality 
\meqn{2}{
\label{eqn:IOTokenRate}
&\lim_k\frac{N^I_k}{k} = \frac{\lambda}{\alpha_I} \bar T^\pi,&&\lim_k\frac{N^J_k}{k} = \frac{\lambda}{\alpha_J} \bar T^\pi.
}
For any stationary policy $\pi$ that maps state $(W_{k-1},R_{k-1})$ to action $(P_k, \cD_k) \in \cB(W_{k-1},R_{k-1})$, it follows from the definition of $\gamma_\theta$, that 
\EQ{
\inner{\theta, (\norm{P_k}_1,D_k)}\le  \gamma_\theta T(\norm{P_k}_1, D_k). 
} 
The following almost sure inequality follows by taking the limit on both sides, and strong law of large numbers applied to sequence of nominal actions $A \in \cM(\cA)$, we obtain 
\EQN{
\label{eqn:PDTRUB}
\limsup_{k\to\infty}\frac1k \sum_{j=1}^k\inner{\theta, (\norm{P_j}_1, D_j)} \le \gamma_\theta \bar T^\pi. 
}
Dividing by $k$, taking limit $k \to \infty$ on both sides of \eqref{eqn:AuxDiffLyap}, substituting \eqref{eqn:IOTokenRate}, \eqref{eqn:PDTRUB}, and using the definition of $d_\lambda$, we obtain 
\EQ{
\liminf_{k\to\infty}\frac{V_k}{k} \ge \bar T^\pi\inner{\theta,d_\lambda} - \gamma_\theta\bar T^\pi =\delta\bar T^\pi > 0.
}
Hence, we have $V_k \to \infty$ almost surely as $k\to\infty$. 
This implies that under any scheduling policy $V_k$ diverges as $k \to \infty$. 
This establishes the proposition. 
\section{Proofs from Section \ref{sec:Analysis}}
\label{app:ProofsAnalysis}

\subsection{Proof of Lemma \ref{lem:NumPrompts}}
\label{app:ProofNumPrompts}
We define the set of $\ell$ non-zero partitions of positive integer $r$ as 
\EQ{
B(\ell, r) \triangleq \set{j \in \N^\ell: j_1+ \dots +j_\ell = r} 
}
which has cardinality $\abs{B(\ell,r)} = \binom{r-1}{\ell-1}$. 
This is due to the fact that each $j$ is partitioning $r-\ell$ failures with $\ell-1$ successes.  
We further observe that 
\EQ{
\set{S_{k,\ell}=r} = \cup_{k \in B(\ell, r)}\cap_{n\in \cA_k(\ell)}\set{W_{k,n}= j_n}.
}
Since $W_{k,n}$ are \iid geometric with success probability $\alpha_I$, we get for any $j \in B(\ell,r)$
\EQ{
P\Big(\cap_{n \in \cA_k(\ell)}\set{W_{k,n}= j_n}\Big) 
= (1-\alpha_I)^{r-\ell}\alpha_I^\ell.
}
The result follows from the addition of probabilities for disjoint union of events. 

\subsection{Proof of Lemma \ref{lem:PrefComp}}
\label{app:ProofPrefComp}
From the definition of $\zeta_k$, 
we can write $\setIn{\zeta_k \ge \ell} = \setIn{S_{k,\ell}\le \norm{P_k}_1}$. 
From the memoryless property of geometric distributions $W_{k,n}$ is independent of past, 
Summing over all $\ell \in \N$, we obtain 
\EQ{
\sum_{\ell \in \N}\setIn{\zeta_k \ge \ell} =  \sum_{\ell \in \N}\setIn{S_{k,\ell} \le \norm{P_k}_1}. 
}
Taking conditional expectation on both sides, using the fact that $\zeta_k$ is a discrete random variable, rearranging terms, and binomial theorem, we obtain 
\eq{
\E[\zeta_k \mid \norm{P_k}_1]  =  \sum_{r=1}^{\norm{P_k}_1}\alpha_I\sum_{\ell =0}^{r-1}\binom{r-1}{\ell}(1-\alpha_I)^{r-1-\ell}\alpha_I^{\ell}. 
}
To compute the second moment, we observe that for each $\ell \in \N$, 
\EQ{
\sum_{\ell \in \N}\ell\setIn{\zeta_k \ge \ell} =  \sum_{\ell \in \N}\ell\setIn{S_{k,\ell} \le \norm{P_k}_1}. 
}
Taking conditional expectation on both sides, using the fact that $\zeta_k$ is a discrete random variable, rearranging terms, and binomial theorem, we obtain 
\EQ{
\E[\zeta_k(\zeta_k-1) \mid \norm{P_k}_1] 
= 2\sum_{r=1}^{\norm{P_k}_1}\alpha_I^2(r-1).
}
%

\subsection{Proof of Lemma \ref{lem:DecComp}}
\label{app:ProofDecComp}
In each GPU iteration $k$, the indicator that $n$th prefilled prompt in the running queue can have a decode completion is denoted by $E_{k,n} \triangleq \setIn{R_{k-1,n} = 1}$. 
Recall that $\cD_k \subseteq \cY_{k-1}$ is the subset of prefilled tokens selected for decode batch. 
The set and the number of prompts that get decoded in this iteration are 
\meqn{2}{
\label{eqn:Dep}
&\cZ_k \triangleq \set{n \in \cD_k: R_{k-1,n}=1},&&Z_k = \sum_{n \in \cD_k}E_{k,n}.
} 
Since the output token length is \iid geometric with success probability $\alpha_J$, it follows that 
$(E_{k,n})$ is \iid Bernoulli with mean $\alpha_J$. 
It follows that conditioned on the decode batch size $D_k$, the number of completed decodes in iteration $k$ is a Binomial random variable with parameters $(D_k, \alpha_J)$. 

\subsection{Proof of Proposition \ref{prop:MC}}
\label{app:ProofMC}
From \eqref{eqn:WQEvol}, we can write the evolution of number of prompts 
in the waiting queue, as
\EQ{
X_k = X_{k-1} + \xi_k - \zeta_k. 
} 
From \eqref{eqn:RQEvol}, we can write the evolution of number of prompts 
in the running queue, as
\EQ{
Y_k = Y_{k-1} + \zeta_k -Z_k. 
}
We observe that the number of arriving tokens $N^I_k-N^I_{k-1}$ depends on the GPU iteration length $T_k$ which in turn depends on $(\norm{P_k}_1, D_k)$. 
The number of prefill tokens $\norm{P_k}_1$ and the number of decode tokens $D_k$, depend on policy $\pi$ and previous state $(\norm{W_{k-1}}_1,\norm{R_{k-1}}_1)$. 
Conditioned on the action $(\norm{P_k}_1, D_k)$, random variables $\xi_k, \zeta_k$, and $Z_k$ are independent of past from Poisson arrivals, Lemma \ref{lem:PrefComp}, and Lemma \ref{lem:DecComp}, respectively. 
Thus, together with the random representation theorem in \cite{kallenberg2002foundations}, it follows  that $((\norm{W_k}_1, \norm{R_k}_1): k \in \Z_+)$ forms a Markov chain. 
\subsection{Proof of Theorem \ref{thm:Stability}}
\label{app:ProofStability}
For the stochastic policy $\Pi$ and geometrically distributed input and output tokens, we can define the history of the process until GPU iteration $k$ as 
\EQ{
\sG^\Pi_k \triangleq \sigma(X_0, Y_0, \dots, X_k, Y_k, \xi_k, A_k). 
}
Consider $\bar T, \bar a$ defined in \eqref{eqn:NominalMeans}. 
Under stochastic policy $\Pi$, we denote the mean GPU iteration length as $\bar T^\Pi$. 
From the monotonicity of GPU iteration length and definition of $\Pi$ and $\eta$, we observe that 
\EQN{
\label{eqn:Monotone}
\bar T^\Pi 
\le \bar T. 
}
When $M=\infty$, the number of running queue is not constrained, and hence prefill processing is never
blocked by the running-queue capacity.
We define partitions of all possible states $(x,y)$ into following sets  
\meq{2}{
&S_1 \triangleq \set{x \wedge y > C}, &&S_2 \triangleq \set{x \le C < y }, \\
&S_3 \triangleq \set{x > C \ge y}.
} 
We note that the sets $S_1, S_2, S_3$ are infinite.  
For each $j \in [3]$, we define $S_{k,j} = \Ind{S_j}(X_k, Y_k)$. 
Since nominal actions are \iid under stochastic policy $\Pi$, it follows that $\E[A_{k+1}\mid \sG^\Pi_k] = \bar a$, and the conditional expectation of feasible random coarse action $\E[\eta(A_{k+1})\mid \sG^\Pi_k] $ is lower bounded as
\EQN{
\label{eqn:MeanNominalActionLB}
\Big(\bar a \Ind{S_{k,1}}+ (\bar a_1, 0)\Ind{S_{k,3}} + (0, \bar a_2)\Ind{S_{k,2}}\Big).
}
We define the Lyapunov function at each iteration $k$ as 
\EQN{
\label{eqn:Lyap}
V_k \triangleq ((X_k + Y_k)^2 + wX_k^2). 
}
The conditional Lyapunov drift at GPU iteration $k$ is defined as 
\EQN{
\label{eqn:Drift}
\Delta_k \triangleq \E[V_{k}-V_{k-1}\mid\sG^\Pi_{k-1}]. 
}
From the definition of Lyapunov function in \eqref{eqn:Lyap} and conditional Lyapunov drift in \eqref{eqn:Drift}, 
we can write the conditional drift for this iteration $k$ as
\eq{
\Delta_k 
&= 2(X_{k-1} + Y_{k-1})\E[(\xi_k -Z_k)\mid\sG^{\Pi}_{k-1}] \\
&+  2wX_{k-1}\E[(\xi_{k} - \zeta_{k})\mid\sG^{\Pi}_{k-1}] \\
&+ \E[(\xi_k-Z_k)^2+w(\xi_k-\zeta_k)^2\mid\sG^{\Pi}_{k-1}].
}
Next, we verify the boundedness of the second-order term. 
We expand the terms and use the conditional independence of $\xi_k$, $\zeta_k$, and $Z_k$, together with the expressions for their first and second moments, and tower property of conditional expectation, to write 
\eq{
&\E[(\xi_k-Z_k)^2+w(\xi_k-\zeta_k)^2\mid\sG^{\Pi}_{k-1}] 
= \E[(1+w)\lambda T_k \\
&+w(1-\alpha_I)\alpha_I\norm{P_k}_1 + (1-\alpha_J)\alpha_J Z_k \\
&+ (\lambda T_k -\alpha_JZ_k)^2+ w(\lambda T_k- \alpha_I\norm{P_k}_1)^2\mid \sG^{\Pi}_{k-1}].
}
Since $\norm{P_k}_1+D_k \le C$ and $\cA$ is bounded, we have $T_k \le \bT \triangleq \max_{a \in \cA}T_a$. 
Hence, we can define
\EQN{
\label{eqn:DriftConst}
K_w \triangleq (1+w)\Big(\lambda\bT+\frac C4 + (\lambda\bT+C)^2\Big).
}
Recall that $\lambda < \lambda^\ast$ and hence using \eqref{eqn:NominalMeansAux1}, we can define a positive vector 
\EQN{
\label{eqn:Error}
\epsilon \triangleq \bar a - d_\lambda \bar T > 0. 
}
In terms of constant $K_w$ defined in \eqref{eqn:DriftConst}, vector $\epsilon$ defined in \eqref{eqn:Error}, mean GPU iteration time $\bar T$ under nominal actions that satisfy \eqref{eqn:Monotone}, and the lower bound on the conditional expectation of feasible random coarse actions in \eqref{eqn:MeanNominalActionLB}, we can upper bound the Lyapunov drift $\Delta_k$ as 
\eq{
\Delta_k &\le K_w + 2(X_{k-1}+Y_{k-1})(\lambda\bar T - \bar a_2\alpha_J\Ind{S_{k-1,1}\cup S_{k-1,2}})\\
&+2wX_{k-1}(\lambda\bar T - \bar a_1 \alpha_I\Ind{S_{k-1,1}\cup S_{k-1,3}}).
}
We observe that when state $(X_{k-1},Y_{k-1})$ is in state $S_1$, then 
\EQ{
\Delta_k \le K_w -  2(X_{k-1}+Y_{k-1})\alpha_J\epsilon_2 - 2wX_{k-1}\alpha_I\epsilon_1. 
}
Since $\epsilon_1,\epsilon_2 > 0$, for sufficiently large queue lengths the drift is negative. 
When state $(X_{k-1},Y_{k-1})$ is in state $S_2$, then 
\EQ{
\Delta_k \le K_w +  2C\lambda\bT - 2(X_{k-1}+ Y_{k-1})\alpha_J\epsilon_2. 
}
Since $\epsilon_2 > 0$, the drift is negative for sufficiently large $Y_{k-1}$.
When state $(X_{k-1},Y_{k-1})$ is in state $S_3$, then 
\EQ{
\Delta_k \le  K_w + 2C\lambda\bar T  - 2X_{k-1}\Big(w\alpha_I\epsilon_1 - {\lambda\bar T}\Big). 
}
If we choose $w > \frac{\lambda\bar T}{\alpha_I\epsilon_1}$, and the queue $X_{k-1}$ is sufficiently large, we get a negative drift.
Since the conditional Lyapunov drift is negative outside a finite set, from the Foster-Lyapunov Theorem we can say that the markov chain $(X_k,Y_k)$ is positive recurrent. 

\end{document}